\pdfoutput=1
\documentclass{article}
\let\templateaddcontentsline\addcontentsline
\usepackage[preprint]{colm2025_conference}
\let\addcontentsline\templateaddcontentsline
\usepackage{microtype}
\usepackage[table]{xcolor}
\usepackage{graphicx}
\usepackage{booktabs}
\usepackage{lineno}
\usepackage{xspace}
\usepackage{amsmath,amssymb,mathtools}
\usepackage{subcaption}
\usepackage{multirow,makecell}
\usepackage{enumitem}
\usepackage{wrapfig}
\usepackage{float}
\usepackage{listings}
\usepackage{pifont}
\usepackage[most,skins,theorems]{tcolorbox}
\usepackage{hyperref}
\usepackage{url}
\usepackage{cleveref}

\definecolor{darkblue}{rgb}{0,0,0.5}
\definecolor{darkgreen}{RGB}{50,100,0}
\definecolor{darkred}{RGB}{200,0,0}
\definecolor{lightblue}{RGB}{220,235,250}
\hypersetup{colorlinks=true,citecolor=darkblue,linkcolor=darkblue,urlcolor=darkblue}
\crefname{section}{Sec.}{Sec.}

\tcbset{takeawaysbox/.style={
 title=Takeaways,colback=lightblue!80,colframe=black,
 fonttitle=\bfseries\small,coltitle=white,colbacktitle=black,enhanced,
 attach boxed title to top left={xshift=2.5mm,yshift=-2.5mm},
 boxed title style={rounded corners,size=small,colframe=black,colback=black},
 width=\linewidth,arc=3.5mm
}}

\usepackage{amsmath}
\usepackage{algorithm}
\usepackage{algpseudocode}
\usepackage{wrapfig}
\usepackage{booktabs,multirow}
\usepackage{xcolor}

\newcommand{\papertitle}{Agentic Hill Climbing: Test-Time Policy Optimization for Robot Learning}
\newcommand{\paperrunningtitle}{Agentic Test-time Policy Optimization}
\title{\papertitle}
\author{%
  {\normalsize
    Wenxuan Yuan$^{1,*}$ \quad
    Haoyu Wang$^{2,*}$ \quad
    Yiming Yang$^{3}$} \\
  {\normalsize
    \textbf{Xiaohang Tang}$^{3}$ \quad
    \textbf{Zhuo Sun}$^{4,*,\dagger}$ \quad
    \textbf{Xiaoyuan Cheng}$^{3,*,\dagger}$} \\[0.2em]
  {\small
    $^{1}$NTU \quad
    $^{2}$SJTU \quad
    $^{3}$UCL \quad
    $^{4}$SUFE \quad
    \href{https://agentic-ttpo.github.io/}{\textit{Project Page}}}%
}

\begin{document}
\ifcolmsubmission\linenumbers\fi
\maketitle

\begingroup
  \renewcommand{\thefootnote}{}
  \footnotetext{%
    $^{*}$These authors contributed equally.\quad
    $^{\dagger}$Supervising authors.\newline
    Emails: Wenxuan Yuan (\texttt{YUAN0186@e.ntu.edu.sg}),
    Haoyu Wang (\texttt{create\_arc@sjtu.edu.cn}),\newline
    Zhuo Sun (\texttt{zhuosunreid@outlook.com}),
    Xiaoyuan Cheng (\texttt{ucesxc4@ucl.ac.uk}).%
  }
\endgroup
\lhead{\paperrunningtitle}

\vspace{-18pt}
\begin{abstract}
Must a robot reason at every step to benefit from a general-purpose agent's capabilities? We investigate a different paradigm: using agent computation to improve a robot policy rather than requiring the agent to control the robot at deployment. The central question is how external knowledge can become behavior that a foundation policy can execute on its own. We introduce Agentic Test-Time Policy Optimization for robot learning, which does policy improvement via a cycle of experience, imagination, and learning (as shown in Fig.~\ref{fig:framework}). The foundation policy provides a behavioral prior; an agent constructs a simulator through an agentic harness and searches for local corrections to policy failures; and a shared agentic rubric guides behavioral evaluation and policy refinement. Test-time compute scales through search depth: each iteration uses execution feedback to revise corrections and evaluate how the policy continues after intervention. This separates the computation used to discover better behavior from the computation required to execute it. Across multiple models, environments, benchmarks, and on a real robot, we study how deeper agent-guided search improves task execution and how subsequent learning improves policy performance. The results support a paradigm in which external agent capabilities contribute to policy improvement while deployment retains real-time control without online agent intervention.
\end{abstract}

\vspace{-20pt}
\begin{figure}[h]
\centering
\includegraphics[width=0.95\textwidth]{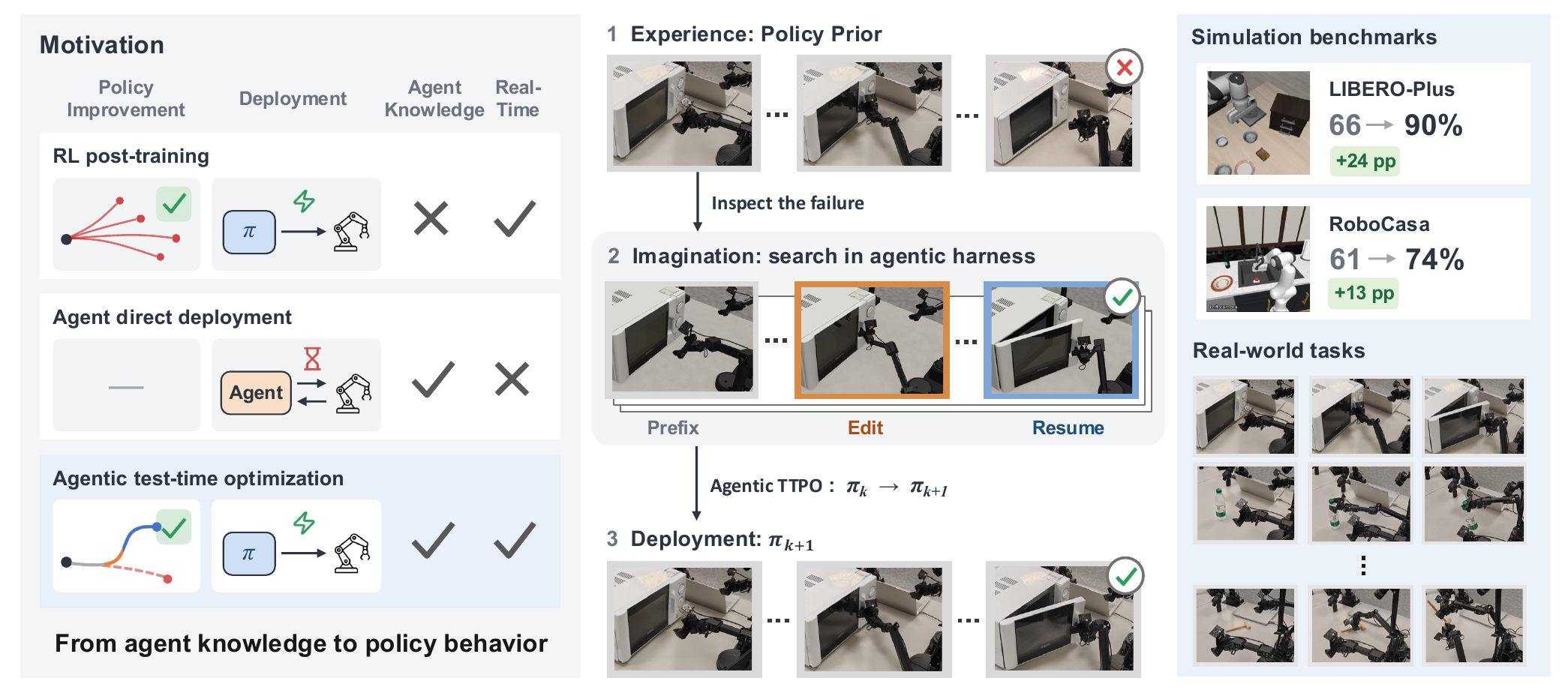}
\caption{\textbf{Agentic Test-Time Policy Optimization turns agent knowledge into policy behavior.}
\textbf{Left:} Unlike RL post-training or direct agent deployment, our paradigm transfers external agent knowledge into foundation policies while preserving real-time control. 
\textbf{Middle:} The policy fails in real robots (1); the agent searches with test-time scaling for a local correction via prefix, edit, and resume (2); the updated policy $\pi_{k+1}$ is deployed on its own (3).
\textbf{Right:} Success rate improves from 66\% to 90\% on LIBERO-Plus and from 61\% to 74\% on RoboCasa, with transfer to real-world tasks.}
\label{fig:framework}
\end{figure}

\clearpage
\tableofcontents
\clearpage
\section{Introduction}\label{sec:introduction}
Robot policies can improve through both experience \citep{silver2025welcome, sutton1998reinforcement} and imagination \citep{bertsekas2022lessons, ha2018world}. Learning from experience grounds policy improvement in observed interactions: demonstrations provide examples of successful behavior, while a robot’s own attempts reveal how its actions affect the environment and where its current policy fails. These observations support learning through imitation \citep{hussein2017imitation, janner2022planning, chi2025diffusion}, reward signals \citep{luo2025precise, ibarz2021train}, or failure recovery \citep{liu2026recova}. Learning from imagination uses simulators \citep{wang2025embodiedreamer} or learned dynamics \citep{liao2026supermimic, cheng2026scaling} to explore the consequences of candidate actions before executing them in the physical world. By rolling out alternative behaviors and evaluating their predicted outcomes, a robot can search for better strategies beyond those already observed. The two sources are complementary: experience anchors learning in physical outcomes, while imagination expands the range of behaviors that can be explored with limited real-world interaction.

Pretrained robot policies learn from experience primarily through human demonstrations. Vision-Language-Action (VLA) models such as RT-2 and the $\pi$ family learn to map images and instructions to actions~\citep{rt2, black2024pi_0, pi05, intelligence2026pi}, while World Action Models (WAMs) learn to predict future videos and actions together~\citep{ye2026world, fastwam, wang2026world}. These policies can attempt diverse tasks, but pretraining and mid-training do not guarantee successful execution at deployment—for example, a policy may reach the correct object yet fail to grasp it. Reinforcement learning (RL) post-training improves the policy by reinforcing high-reward behaviors discovered through exploration. However, when the initial policy assigns negligible probability to successful behaviors, these behaviors are rarely sampled, leaving little reward signal to guide the policy toward them \citep{yue2026does}. Consequently, even costly RL post-training may fail to discover effective policies. Overcoming this limitation requires introducing new knowledge beyond the pretrained policy’s behavioral distribution to guide exploration toward successful behaviors that the policy would otherwise be unlikely to discover. 

An agentic framework offers a way to introduce such knowledge at test time \citep{snell2024scaling, kim2026scaling, yang2026gta1}. A general-purpose agent can draw on its broader knowledge to interpret policy failures and propose behavioral corrections that the pretrained policy is unlikely to discover on its own \citep{sharma2026roboarcade, liu2026recova}. Recent research further suggests that agents can construct high-fidelity simulators \citep{lin2026frontier3dbench}, providing an environment in which these corrections can be explored and evaluated. This enables test-time scaling compute through imagination in simulation: additional computation can be used to generate candidate corrections, simulate their consequences, and refine them based on execution feedback. By turning external knowledge into successful simulated experience, an agentic framework can expand exploration beyond the pretrained policy's behavioral distribution and provide new training signals for policy refinement.

These developments suggest a broader view of policy improvement beyond supervised fine-tuning (SFT) and RL: an agent can actively construct new learning experiences by combining external knowledge with test-time scaling compute in a simulator. 
We ask how this experience can improve the foundation policy itself, rather than merely help an agent complete tasks on its behalf. To investigate this question, we introduce \emph{Agentic Test-Time Policy Optimization}\footnote{We call it \textit{agentic test-time policy optimization} because it runs optimization on the test tasks themselves, with no true labels and supervision: the rewards use heuristic rubrics from general agents.} (Fig.~\ref{fig:AgenticTTPO}) with three components: 

1) an agent constructs a simulator through an agentic harness, in which a foundation policy serves as a behavioral prior for rollout generation; 

2) an agent scales test-time computation to explore and refine these rollouts, converting additional compute into higher-quality experience, so that policy performance scales with the compute budget;

3) an agentic rubric guides the selection of resulting experience for policy learning via RL. Together, these components internalize external agent capabilities within the foundation policy, enabling real-time inference at deployment without online agent intervention.
\section{Related Work}\label{sec:related}

\paragraph{From observed experience to imagined alternatives.}
Policy learning need not be limited to interactions
already collected. Dyna established a framework in
which real experience and model-based planning jointly
support learning~\citep{sutton1990dyna}.
World Models and Dreamer extend this principle through
learned dynamics, allowing policies to improve inside
imagined environments~\citep{ha2018world,dreamerv3}.
Generating experience, however, introduces questions
about its reliability and purpose: MBPO limits model
error through short rollouts branched from real
data~\citep{mbpo}, while MuZero learns predictions
specifically useful for search~\citep{muzero}.
Together, these approaches establish how imagined
consequences can support improvement. They also
motivate a complementary question: what knowledge
should guide the behaviors being imagined?

\paragraph{From external knowledge to behavioral proposals.}
Language models provide a source of knowledge beyond
a robot's own interaction history.
SayCan grounds this knowledge in available skills,
and Inner Monologue incorporates execution feedback
into planning~\citep{saycan,innermonologue}.
Code as Policies and VoxPoser translate language into
executable programs and spatial objectives,
respectively~\citep{codeaspolicies,voxposer}.
External knowledge can also shape how behavior is
learned: Eureka generates reward programs, while
DrEureka designs rewards and domain randomization
for sim-to-real transfer~\citep{eureka,dreureka}.
These interfaces connect semantic reasoning to
physical behavior at different levels.
For pretrained policies, they suggest using external
knowledge to propose alternatives when the policy's
own attempts fail, with execution providing the
evidence needed to assess those proposals.

\paragraph{From additional computation to better behavior.}
Turning proposals into improvements requires a
mechanism for search and evaluation.
Guided Policy Search uses trajectory optimization
to guide policy learning~\citep{guidedpolicysearch};
Expert Iteration and AlphaZero establish reciprocal
loops in which policies guide search and search
improves policies~\citep{expertiteration,alphazero}.
MPO formalizes a related separation between improving
a behavior distribution and fitting a parametric
policy~\citep{mpo}.
Work on language-model test-time scaling further
examines how computation should be allocated to
refinement and search~\citep{snell2024scaling}.
This lineage distinguishes the capacity to execute
a behavior from the computation used to discover it.
In robotics, iterative simulated feedback provides
a way to spend additional computation on revising
behavior before committing to a policy update.

\paragraph{From assisted success to autonomous competence.}
A better searched behavior does not by itself imply
a better standalone policy.
DAgger highlights the importance of supervision on
states visited by the learner~\citep{dagger}, while
policy distillation studies transferring behavior
between networks~\citep{policydistill}.
RLPD and SERL connect prior experience with online
reinforcement learning~\citep{rlpd,serl}.
Agentic-Teacher directly addresses the generation
and curation of recovery demonstrations for VLA
post-training~\citep{agenticteacher}.
Our work brings these questions together around
localized agent intervention: the agent edits an
action chunk, the policy generates the continuation,
and simulated feedback informs further refinement.
We study how search depth affects assisted execution
and how rubric-guided learning affects subsequent
standalone performance, distinguishing improvements
found with an agent from capabilities retained
without one.
\section{Method}\label{sec:method}

\begin{figure}
    \centering
    \includegraphics[width=0.99\linewidth]{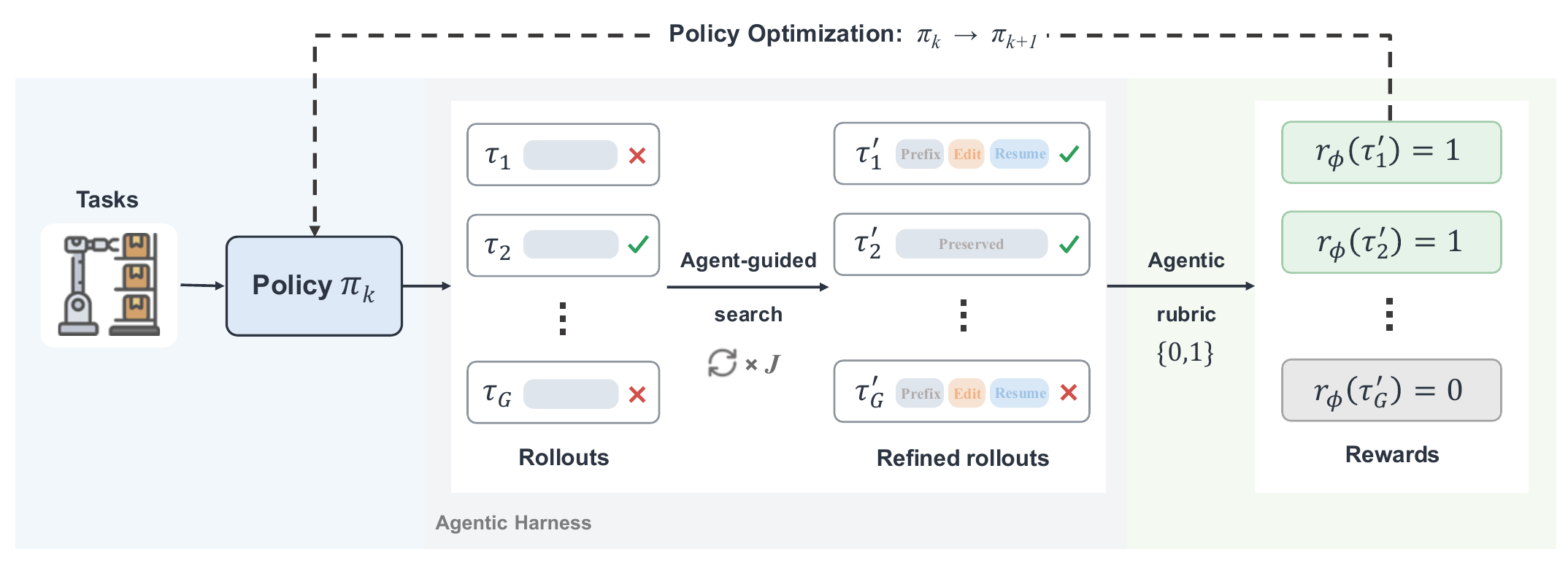}
    \caption{\textbf{Overview of Method.}
At round $k$, the policy $\pi_k$ generates rollouts in a simulator built with an agentic harness. The agent refines failed rollouts over $J$ search iterations, each replaying the prefix, editing a local action chunk, and resuming $\pi_k$; successful rollouts are preserved. A binary agentic rubric $r_\phi \in \{0,1\}$ scores the refined rollouts, and the resulting rewards drive the policy update $\pi_k \rightarrow \pi_{k+1}$.}
    \label{fig:AgenticTTPO}
\end{figure}

\begin{figure}[ht]
    \centering
    \includegraphics[width=0.9\linewidth]{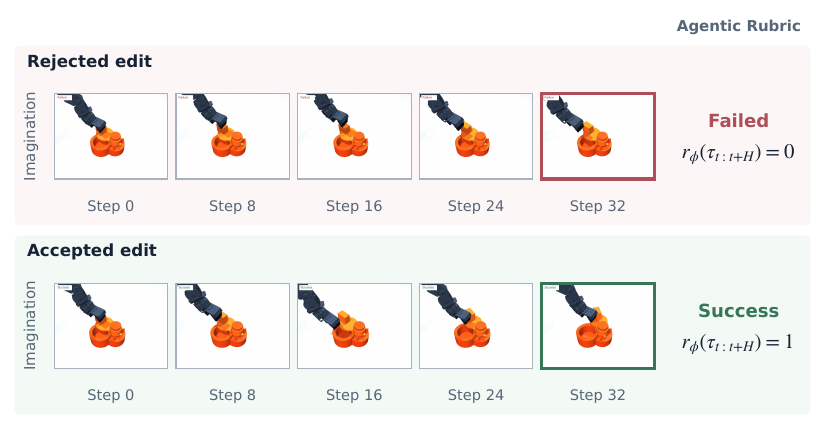}
    \caption{\textbf{An example of the agentic rubric on a real-robot task.} Task: \emph{``Rotate the orange swivel lid to fully uncover the circular opening.''} Two candidate edits of the same failed real-robot rollout, rendered in the simulator constructed by the agent (\emph{Imagination}). Each edit spans $H=32$ steps starting at step $t$ of the rollout. The rubric scores the edited segment, $r_\phi(\tau_{t:t+H}) \in \{0,1\}$: it rejects the first edit (top, red) and accepts the second (bottom, green). The accepted edit is then executed on the robot.}
    \label{fig:rubric-real-robot}
\end{figure}

Our goal is to improve a pretrained robot policy
$\pi_0$ by maximizing expected task return:
\begin{equation}
    \max_{\theta}
    \mathbb{E}_{\tau\sim p_{\pi_\theta}}
    [R(\tau)],
    \label{eq:objective}
\end{equation}
where $\tau$ denotes a rollout and $R(\tau)$ measures
task performance, such as binary success.
At round $k$, the current policy $\pi_k=\pi_{\theta_k}$
provides a behavioral prior for agent-guided search.
The agent explores corrections in simulation, and the
resulting experience supports continued policy learning.
A shared binary agentic rubric $r_\phi(\tau) \in \{0,1\}$ evaluates behavior throughout search and learning.
(see Fig.~\ref{fig:rubric-real-robot}).

\paragraph{Policy improvement as distribution refinement.}
Let $p_k(\tau)$ denote the rollout distribution induced
by $\pi_k$ in the simulator. We view search as constructing
an improved distribution while retaining the policy's
existing competence:
\begin{equation}
    q_k^\star
    =
    \arg\max_q
    \left\{
        \mathbb{E}_{\tau\sim q}[r_\phi(\tau)]
        -
        \frac{1}{\beta}
        D_{\mathrm{KL}}(q\,\|\,p_k)
    \right\}.
    \label{eq:regularized_improvement}
\end{equation}
This idealized objective has a solution:
\begin{equation}
    q_k^\star(\tau)
    =
    \frac{1}{Z_k}
    \underbrace{p_k(\tau)}_{\text{behavioral prior}}
    \underbrace{\exp(\beta r_\phi(\tau))}_{\text{rubric weighting}},
    \label{eq:reward_tilted_prior}
\end{equation}
where $Z_k$ is an intractable partition function, $\beta>0$ controls the strength of reweighting (see more in Eq.~\eqref{eq:derivation} from Appendix~\ref{app:analysis}).
However, reweighting alone cannot efficiently recover
successful behaviors that are rarely sampled from $p_k$.
The agent therefore introduces corrections informed by
external knowledge, while the simulator tests their
consequences. The rubric serves as a practical surrogate
for task return.
\paragraph{Agent-guided hill climbing and test-time scaling.}
The agent constructs a simulator using an agentic harness
and iteratively refines rollouts within it.
Starting from $q_{k,0}=p_k$, the agent samples a rollout,
modifies a local action chunk, and returns control to
$\pi_k$ to generate the continuation. Let
$K_\phi(\tau'\mid\tau,\mathcal H_{k,j})$ denote this
proposal process, conditioned on the search history
$\mathcal H_{k,j}$. Candidate generation and evaluation
yield the update
\begin{equation}
\begin{aligned}
    \bar q_{k,j}(\tau')
    &=
    \int q_{k,j}(\tau)
    K_\phi(\tau'\mid\tau,\mathcal H_{k,j})\,d\tau,\\
    q_{k,j+1}(\tau')
    &=
    \frac{1}{Z_{k,j}}
    \bar q_{k,j}(\tau')
    \exp\!\left(\eta_j r_\phi(\tau')\right).
\end{aligned}
\label{eq:probabilistic_hill_climbing}
\end{equation}
Here, $\eta_j>0$ controls selection pressure.
Local proposals introduce behavioral alternatives,
while rubric-based selection favors promising candidates.
For $J$ iterations, choosing
$\sum_{j=0}^{J-1}\eta_j=\beta$ recovers
Eq.~\eqref{eq:reward_tilted_prior} when the proposal
kernel leaves rollouts unchanged; more results can be found in Eq.~\eqref{eq:selection_gain} in Appendix~\ref{app:analysis}.

\begin{figure}[ht]
    \centering
    \includegraphics[width=\linewidth]{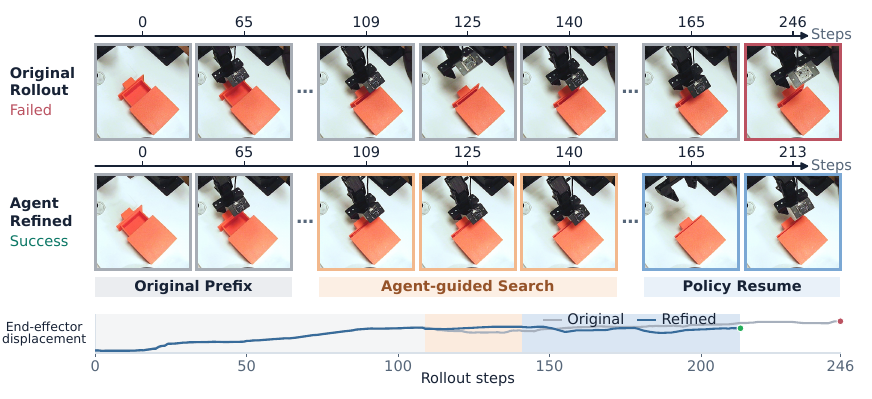}
    \caption{\textbf{An example of a single-chunk edit on a real robot.} Task: \emph{``Close the orange drawer.''} The original rollout fails after 246 steps. The agent edits one action chunk starting at step 109 to advance the gripper inward along the drawer rails and briefly hold position (orange); the policy then resumes (blue) and succeeds at step 213. The bottom plot shows the end-effector displacement for both rollouts.}
    \label{fig:case-main}
\end{figure}

Test-time computation scales with the search depth $J$.
Each iteration adds simulated execution feedback to
$\mathcal H_{k,j}$, allowing the agent to reconsider
earlier corrections and address failures revealed by
the policy's continuation. Deeper search thus supports
successive cycles of diagnosis, intervention, and
evaluation, with proposals informed by the outcomes
of previous attempts. The foundation policy remains
fixed throughout search; additional computation is
allocated to refining behavior before policy learning.
Our experiments evaluate how increasing search depth
affects task success. Successful rollouts selected by
the rubric are retained in $\mathcal D_k$.

\begin{algorithm}[t]
\caption{Agentic Test-Time Policy Optimization}
\label{alg:agentic_optimization}
\small
\begin{algorithmic}[1]
\Require Policy $\pi_{\theta_0}$, agent $\phi$, rubric $r_\phi$,
rounds $K$, search depth $J$, group size $G$
\State Construct simulator $\mathcal S$ using the agentic harness
\For{$k=0,\ldots,K-1$}
    \State Freeze $\pi_k\gets\pi_{\theta_k}$;
    initialize $q_{k,0}\gets p_k$, $\mathcal H\gets\emptyset$
    \For{$j=0,\ldots,J-1$}
        \State Restore $\mathcal S$ to the intervention state and
        execute the corrected action chunk; resume $\pi_k$ from
        new observations to complete the rollout
        
        \State Score the completed rollout with $r_\phi$ and
        check task success; append the correction, rollout,
        and execution feedback to $\mathcal H$
        
        \State Approximate $q_{k,j+1}$ by resampling candidate
        rollouts with weights proportional to
        $\exp(\eta_j r_\phi(\tau))$
    \EndFor
    \State Retain successful search rollouts in $\mathcal D_k$
    \State Collect fresh groups of $G$ rollouts under $\pi_k$
    \State Compute rubric advantages via
    Eq.~\eqref{eq:group_advantage}
    \State Initialize $\theta\gets\theta_k$
    \State Optimize $\theta$ using the Flow-GRPO objective
    in Eq.~\eqref{eq:policy_internalization}
    \State $\theta_{k+1}\gets\theta$
\EndFor
\State \Return $\pi_{\theta_K}$
\end{algorithmic}
\end{algorithm}

\paragraph{Rubric-guided policy optimization.}
We adapt Flow-GRPO~\citep{liu2026flow} to refine the
foundation policy using the same agentic rubric as
the search. For each task and initial simulator state,
we collect $G$ rollouts under $\pi_k$ and compute
group-relative advantages:
\begin{equation}
    \hat A_i
    =
    \frac{r_\phi(\tau_i)-\bar r_\phi}
    {\sigma_r+\varepsilon_{\mathrm{num}}},
    \label{eq:group_advantage}
\end{equation}
where $\bar r_\phi$ and $\sigma_r$ are the mean and
standard deviation of the group scores, as well as stabilizing denominator $\varepsilon_{\mathrm{num}}$.

During training, an SDE sampler generates each action
chunk through Gaussian denoising transitions
$x_{i,t}^{M}\rightarrow\cdots\rightarrow x_{i,t}^{0}
=a_{i,t}$. Let $P_\theta^m$ denote the transition
distribution at denoising step $m$. We define
\begin{equation}
    \rho_{i,t,m}(\theta)
    =
    \frac{
        P_\theta^m(x_{i,t}^{m-1}\mid x_{i,t}^{m},s_{i,t})
    }{
        P_{\theta_k}^m(x_{i,t}^{m-1}\mid x_{i,t}^{m},s_{i,t})
    },
    \label{eq:flow_grpo_ratio}
\end{equation}
and minimize the clipped, regularized objective
\begin{equation}
\begin{aligned}
    \mathcal L(\theta)
    =-\mathbb E_{i,t,m}\Big[
    \min\big\{&
        \rho_{i,t,m}(\theta)\hat A_i, \operatorname{clip}\big(
        \rho_{i,t,m}(\theta),1-\delta,1+\delta
        \big)\hat A_i
    \big\}\Big]\\
    &+\lambda\,
    \mathbb E_{i,t,m}\left[
        c_m\|\Delta v_{i,t,m}(\theta)\|_2^2
    \right],
    \label{eq:policy_internalization}
\end{aligned}
\end{equation}
where the expectations are over the collected groups $i$,
environment steps $t$, and denoising steps $m$, regularization coefficient $\lambda$ and
\begin{equation}
\begin{aligned}
    \Delta v_{i,t,m}(\theta)
    =
    v_\theta(x_{i,t}^{m},u_m,s_{i,t})
    -
    v_{\theta_k}(x_{i,t}^{m},u_m,s_{i,t}).
\end{aligned}
\end{equation}
Under the formulation of reverse-time SDE \citep{anderson1982reverse}, the velocity
penalty equals the Gaussian transition KL, with
\begin{equation}
    c_m
    =
    \frac{h_m}{2}
    \left(
        \frac{1}{\sigma_m}
        +\frac{\sigma_m(1-u_m)}{2u_m}
    \right)^2.
    \label{eq:velocity_kl}
\end{equation}
Here, $u_m$, $h_m$, and $\sigma_m$ denote flow time,
step size, and diffusion coefficient (see more in Appendix~\ref{app:analysis}), respectively;
$\theta_k$ remains frozen during the update.
Group-relative rewards encourage higher-scoring
behavior, while clipping and KL regularization reduce catastrophic forgetting. The updated policy executes directly at deployment without online agent intervention. The entire algorithm can be found in Algorithm~\ref{alg:agentic_optimization} and Fig.~\ref{fig:AgenticTTPO}. 

\section{Experiments}\label{sec:experiments}
\subsection{Experimental Setup}

\paragraph{Benchmarks and tasks.}
We evaluate on three simulation benchmarks and a set of real-world tasks.
\textbf{LIBERO-Plus}~\citep{fei2025liberoplus} extends LIBERO with perturbations to camera viewpoint, robot initial state, language instruction, lighting, background, sensor noise, and object layout; we report results on its four suites (Spatial, Object, Goal, and Long).
\textbf{RoboCasa}~\citep{nasiriany2024robocasa} covers 24 kitchen manipulation tasks, which we optimize jointly with a single policy.
\textbf{RoboTwin~2.0}~\citep{chen2025robotwin} contains 50 bimanual tasks; we use its Randomized setting, denoted (R).
The real-world tasks are six manipulation tasks on a NexArm robot involving a box, a swivel lid, and a drawer (Appendix~\ref{app:real}).
We apply our method to two foundation policies spanning vision-language-action models (VLAs) and world-action models (WAMs): $\pi_{0.5}$~\citep{pi05} and Fast-WAM~\citep{fastwam}. On the simulation benchmarks, no ground-truth demonstrations of the test tasks are used during optimization; all supervision comes from the agentic rubric. On the real robot, the simulation covers only the edited segment, so whether a correction leads to task success is verified by executing it on the robot, with the outcome judged by a human operator.

\paragraph{Baselines and metrics.}
We compare against three kinds of post-training:
(i) \textbf{SFT}, which fine-tunes the same base policy;
(ii) \textbf{OpenVLA-OFT+}~\citep{fei2025liberoplus}, which fine-tunes OpenVLA-OFT on LIBERO-Plus data; and
(iii) \textbf{SRPO}~\citep{fei2025srpo}, an RL post-training method applied to OpenVLA-One.
Results for (ii) and (iii) are taken from the original papers.
Our primary metric is \emph{standalone success rate} (\%, higher is better): the success rate of the policy executing on its own, without agent intervention. For search analyses we also report \emph{agentic-search success rate} (\%, higher is better), the fraction of episodes solved after agent refinement, together with API cost in USD and wall-clock time per failed rollout (both lower is better).

\subsection{Main Results}

\paragraph{Q1: Is the paradigm unified across benchmarks and policy types?}
Yes. The agent interacts with a policy only through its rollouts: it inspects a failure, edits an action chunk, and lets the policy resume. Because this relies on the agent's general understanding of tasks and scenes rather than on any policy-specific design, the same procedure applies unchanged across architectures and environments. Table~\ref{tab:main} confirms this. On LIBERO-Plus, it improves Fast-WAM, a world-action model, from 66.4\% to 89.4\%, 11.3 points above SFT on the same base, and the gain holds on the long-horizon suite (59.0\% to 87.5\%). On RoboCasa, it improves $\pi_{0.5}$, a VLA, from 61.5\% to 74.0\% with a single policy optimized jointly over all 24 tasks. The paradigm also compounds with the quality of the prior. Starting from the stronger $\pi_{0.5}$ on LIBERO-Plus, it reaches the best results on Spatial, Object, and Goal (95.5\%, 95.9\%, and 86.7\%) and the best total (91.3\%), above what it reaches from Fast-WAM. A better foundation policy gives the agent a better behavioral prior to search from, so progress in foundation policies and in agents both translate into a better final policy.

\begin{figure}[t]
\centering
\includegraphics[width=0.95\linewidth]{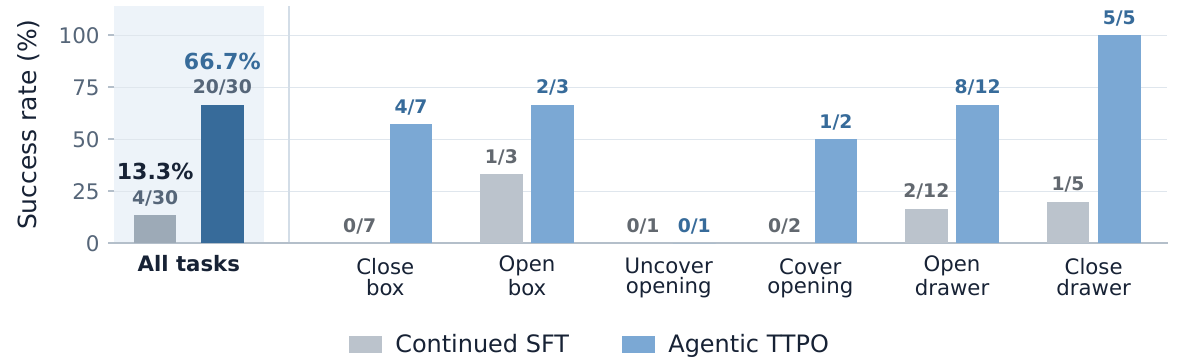}
\caption{\textbf{Real-robot results.} Standalone success on the 30 matched initial arrangements for continued SFT and Agentic TTPO, both starting from the same initial $\pi_{0.5}$. Each label gives the number of successful trials out of the total and the success rate. The six tasks partition the 30 trials.}
\label{fig:real-main}
\end{figure}

The same procedure applies on a real robot. Starting from a $\pi_{0.5}$ policy trained on real demonstrations, we collect 70 failed rollouts on the robot. The agent searches for a local correction in a contact simulation it constructs from the recorded scene, and the selected edit is then executed on the robot, where the policy resumes; 30 corrected rollouts succeed and are used for one round of optimization. On the 30 corresponding initial arrangements, the updated policy succeeds in 66.7\% of the trials (20/30), against 13.3\% (4/30) for continued SFT from the same initial policy (Fig.~\ref{fig:real-main}). Sixteen cases change from failure to success and none from success to failure. As in simulation, the updated policy runs on its own, without the agent.

\begin{table}[ht]
\centering
\caption{\textbf{Main results.} Success rate (\%) of standalone policies on LIBERO-Plus (by task suite), RoboCasa (24 tasks), and RoboTwin~2.0 (50 tasks), before and after post-training. \textbf{Bold} marks the best result in each column; (R) denotes the Randomized setting. OpenVLA-OFT results are from \citet{fei2025liberoplus} and SRPO results are from \citet{fei2025srpo}.}
\label{tab:main}
\small
\setlength{\tabcolsep}{5pt}
\begin{tabular}{@{}lccccccc@{}}
\toprule
& \multicolumn{5}{c}{LIBERO-Plus} & & \\
\cmidrule(lr){2-6}
Method & Spatial & Object & Goal & Long & Total & RoboCasa & RoboTwin 2.0 (R)\\
\midrule
OpenVLA-OFT             & 84.0 & 66.5 & 63.0 & 66.4 & 69.6 & -- & --\\
\quad + OpenVLA-OFT+    & 86.1 & 84.5 & 70.7 & 77.7 & 79.5 & -- & --\\
\addlinespace[2pt]
OpenVLA-One             & --   & --   & --   & --   & 30.7 & -- & --\\
\quad + SRPO            & --   & --   & --   & --   & 82.1 & -- & --\\
\midrule
Fast-WAM                & 65.9 & 75.4 & 65.3 & 59.0 & 66.4 & -- & --\\
\quad + SFT             & 77.2 & 89.2 & 72.3 & 73.8 & 78.1 & -- & --\\
\quad \textbf{+ Agentic TTPO}   & 95.3 & 92.6 & 82.5 & \textbf{87.5} & 89.4 & -- & --\\
\addlinespace[2pt]
$\pi_{0.5}$             & 91.5 & 90.3 & 78.5 & 80.7 & 85.1 & 61.5 & 49.5\\
\quad \textbf{+ Agentic TTPO}   & \textbf{95.5} & \textbf{95.9} & \textbf{86.7} & 87.2 &  \textbf{91.3}  & \textbf{74.0} & \textbf{56.5} \\
\bottomrule
\end{tabular}
\end{table}

\begin{figure}[ht]
    \centering
    \includegraphics[width=0.99\linewidth]{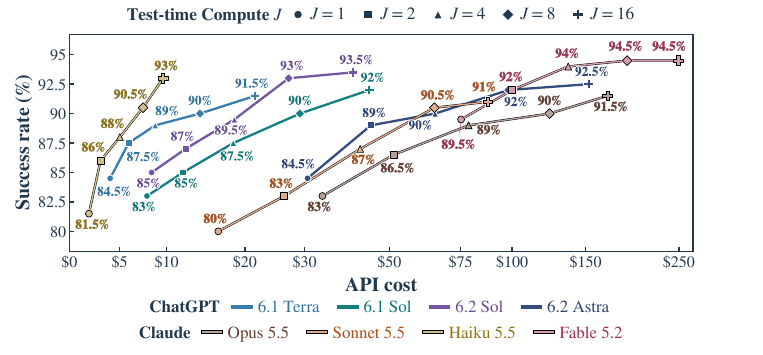}
    \caption{\textbf{Test-time compute scaling.} Each curve traces one agent as the search depth $J$ increases from 1 to 16, with API cost on the horizontal axis. All agents use medium reasoning effort. Deeper agent-guided search improves success for all eight agents.}
    \label{fig:scaling}
\end{figure}

\paragraph{Q2: Does test-time compute translate into performance?} Yes. Search depth $J$ acts as a direct control for performance: spending more compute yields higher success, for every agent we test. Fig.~\ref{fig:scaling} evaluates eight frontier models from two providers at medium reasoning effort, and success increases monotonically with $J$ for all of them, by 5.0 to 11.5 points from $J{=}1$ to $J{=}16$. The scaling comes from execution feedback rather than from longer reasoning alone. Each iteration runs the proposed correction in the simulator and shows the agent how the policy continues afterward, so later proposals are grounded in observed outcomes instead of the agent's initial guess. Depth can therefore compensate for agent capability: the strongest agent, Claude Fable~5.2, gains the least (89.5\% to 94.5\%) and saturates by $J{=}8$, while agents that start lower gain the most. Returns diminish as search deepens, which suggests that the remaining failures are limited by what a single-chunk edit can fix rather than by the search budget. Since all of this compute is spent before policy learning, it raises the policy success without adding any cost at deployment.

\paragraph{Q3: Does a stronger agent push the ceiling of policy optimization higher?} Yes. In our paradigm the policy learns from experience the agent can produce, so the agent's search success bounds what policy optimization can internalize. The failures that matter most are those the policy cannot recover from on its own, and correcting them requires understanding why the behavior failed and what should happen instead. This is exactly where agent capability enters. \citet{pachocki2026perplexity} argues that such general capability is set by progress in pretraining and then elicited by methods applied afterward; our search is one such method, and the policy inherits whatever it elicits. Fig.~\ref{fig:scaling} shows the effect. Claude Fable~5.2 is the best agent at every search depth and saturates at 94.5\%, a level no other agent reaches within our budget, which means it solves failures that remain out of reach for the others even with deeper search. A newer generation likewise lifts the whole curve: GPT-6.2 Sol exceeds GPT-6.1 Sol by 1.5 to 3 points at every depth. Each additional failure the agent solves becomes experience on a case the policy previously could not handle, and the same agent applies a more reliable rubric when scoring behavior for learning. The ceiling of policy optimization therefore rises with the agent, and our paradigm converts progress in general-purpose models into progress in robot policies with no change to the method.

\begin{table}[ht]
\centering
\caption{Training with agent-takeover trajectories. Success rate (\%) on LIBERO-Plus over three seeds.}
\label{tab:data-ablation}
\small
\setlength{\tabcolsep}{6pt}
\begin{tabular}{@{}lcccc@{}}
\toprule
Training data & Seed 1 & Seed 2 & Seed 3 & Mean $\pm$ SD\\
\midrule
\multicolumn{5}{@{}l}{\textit{Base: 33 LIBERO demos}}\\
\quad + 200 LIBERO-Plus demos      & 84 & 80 & 80 & $81.3 \pm 2.3$\\
\quad + 49 agent takeover          & 66 & 20 & 36 & $40.7 \pm 23.4$\\
\midrule
\multicolumn{5}{@{}l}{\textit{Base: 50 LIBERO-Plus demos}}\\
\quad No replacement               & 54 & 56 & 68 & $59.3 \pm 7.6$\\
\quad Replace 25 with agent takeover & 64 & 52 & 56 & $57.3 \pm 6.1$\\
\bottomrule
\end{tabular}
\end{table}

\paragraph{Q4: Must a robot reason at every step to benefit from a general-purpose agent's capabilities?}
No, neither at deployment nor during the search. At deployment, the gains in Table~\ref{tab:main} are measured on standalone policies that run in real time with no agent in the loop. During the search, a single well-placed correction is enough: the agent edits one action chunk and returns control to the policy, and this recovers nearly all the benefit of letting the agent control every remaining step. On fixed evaluation panels (200 episodes each on LIBERO-Plus and RoboCasa, 100 on RoboTwin~2.0), with both strategies applied to the same failed rollouts of the base policy, single-chunk editing stays within 3.5 points of agent takeover on all three benchmarks and exceeds it on RoboTwin~2.0, while takeover requires $1.5$--$5.3\times$ the wall-clock time and $1.4$--$6.5\times$ the API cost (Table~\ref{tab:local-vs-full}). Most failures thus stem from a local mistake rather than from a policy that lacks the skill; once the mistake is corrected, the policy completes the task itself.

Reasoning at every step is not only unnecessary but also harmful to learning. Trajectories in which the agent takes over drift away from the policy's own behavior distribution and make poor training data (Table~\ref{tab:data-ablation}). Starting from 33 LIBERO demos, adding 49 agent-takeover trajectories gives only 40.7\% success and is highly unstable across seeds (20\% to 66\%), compared with 81.3\% from adding 200 LIBERO-Plus demos. With the data budget fixed at 50, replacing half of the LIBERO-Plus demos with takeover trajectories brings no benefit (57.3\% vs.\ 59.3\%). Returning control to the policy keeps the continuation under its own behavior, and the rollout itself tests whether the policy can finish.

\begin{table}[ht]
\centering
\caption{Editing a single action chunk versus letting the agent take over the rest of the rollout. Base is the success rate (\%) of the policy before refinement; Refined is the success rate (\%) after the agent refines the failed rollouts. Time is wall-clock seconds per failed rollout; cost is total API cost in USD. \textbf{Bold} marks the better result.}
\label{tab:local-vs-full}
\small
\setlength{\tabcolsep}{6pt}
\begin{tabular}{@{}lclccc@{}}
\toprule
Benchmark & Base (\%) & Method & Refined (\%) & Time (s) & Cost (\$)\\
\midrule
\multirow{2}{*}{LIBERO-Plus}      & \multirow{2}{*}{67.5} & Single-chunk edit (Ours) & 90.0          & \textbf{344} & \textbf{14.3}\\
                                  &                       & Agent takeover & \textbf{93.5} & 1{,}225      & 51.4\\
\midrule
\multirow{2}{*}{RoboCasa}         & \multirow{2}{*}{58.0} & Single-chunk edit (Ours) & 78.5          & \textbf{212} & \textbf{19.2}\\
                                  &                       & Agent takeover & \textbf{79.0} & 1{,}119      & 125.7\\
\midrule
\multirow{2}{*}{RoboTwin 2.0 (R)} & \multirow{2}{*}{46.0} & Single-chunk edit (Ours) & \textbf{72.0} & \textbf{933} & \textbf{29.0}\\
                                  &                       & Agent takeover & 70.0          & 1{,}381      & 40.4\\
\bottomrule
\end{tabular}
\end{table}

\section{Analysis and Discussion}\label{sec:discussion}
\subsection{Why Does the Method Work?}

\paragraph{Beyond SFT.}
SFT improves behavior only around the modes its demonstrations cover, and wider coverage requires more demonstrations. Our experience is generated around the policy's own failures instead. On the same Fast-WAM base, our method reaches 89.4\% on LIBERO-Plus against 78.1\% for SFT (Table~\ref{tab:main}), without demonstrations of the test tasks.

\paragraph{Beyond RL.}
On long-horizon tasks, a binary outcome gives \textit{$1$ bit} of information for an entire trajectory: a rollout that fails at one key moment is penalized everywhere. RL also only reweights what the policy already samples (Eq.~\eqref{eq:reward_tilted_prior}), so behavior outside the support of $p_k$ is never recovered. The agent addresses both by editing only the failing chunk and by proposing corrections from knowledge external to the policy. A single-chunk edit raises success on failed rollouts from 67.5\% to 90.0\% on LIBERO-Plus and from 58.0\% to 78.5\% on RoboCasa (Table~\ref{tab:local-vs-full}), which suggests that most failures of a competent policy are local.

\paragraph{Combining both through imagination.}
Inside the agentic harness, the agent imagines alternatives to what the policy did: it proposes a correction, executes it in simulation, and observes how the policy continues. Each refined rollout thus contains a success the policy did not produce by itself, as a demonstration would, yet stays close to the policy's own distribution, as RL experience does, because only one chunk is changed. Imagination is limited by compute rather than by human effort or by the policy's exploration, and it scales: success increases monotonically with search depth for all eight agents (Fig.~\ref{fig:scaling}).

\subsection{When Does the Method Fail?}

The method fails when learning moves the policy too far from its prior. We identify two ways this happens.

\paragraph{Corrections far from the policy's distribution.}
Experience helps only if the policy can absorb it. When the agent's correction departs strongly from how the policy behaves, the resulting rollouts stop being useful and can lower performance. The extreme case is agent takeover, where every action after the failure comes from the agent: adding such trajectories to training gives 40.7\% success with high variance across seeds, and substituting them for demonstrations brings no benefit (Table~\ref{tab:data-ablation}). This is why we restrict the agent to a single chunk and let the policy generate the rest.

\noindent
\begin{minipage}[t]{0.42\textwidth}
    \vspace{0pt}
    \centering
    \includegraphics[width=\linewidth]{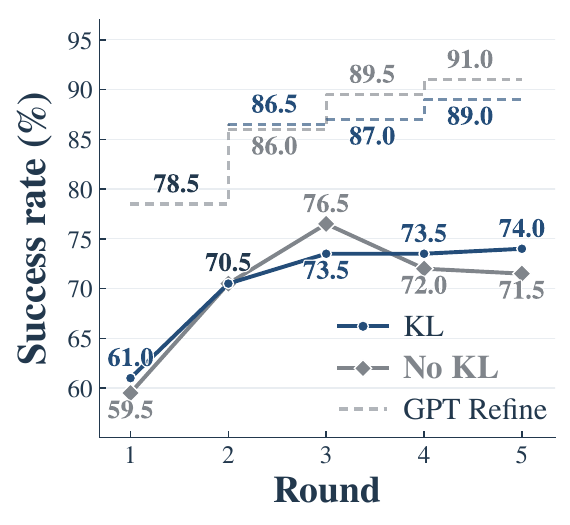}
    \captionof{figure}{\textbf{Effect of KL regularization.} In \emph{GPT Refine}, a GPT agent refines the base policy before rollout. In both \emph{KL} and \emph{No KL}, the base policy learns from these refined rollouts and runs without GPT refinement at deployment. The two variants differ only in whether training includes KL regularization shown in Eq.~\eqref{eq:policy_internalization}.} 
    \label{fig:kl}
\end{minipage}\hfill
\begin{minipage}[t]{0.55\textwidth}
\paragraph{Unconstrained updates across rounds.}
Even with local corrections, repeated optimization can erase what the policy already knows, the catastrophic forgetting long studied in continual learning~\citep{mccloskey1989catastrophic,kirkpatrick2017overcoming}. Fig.~\ref{fig:kl} compares five rounds of optimizing $\pi_{0.5}$ on RoboCasa with and without the KL term; solid lines show standalone success and dashed lines show agentic-search success. Without KL, the policy improves faster at first and peaks at 76.5\% in round 3, then drops to 72.0\% and 71.5\%, even though its agentic-search success keeps rising to 91.0\%. Search continues to find better behavior, but the policy loses competence it had already acquired. With KL, standalone success never decreases and reaches 74.0\% in round 5. The KL term plays the role of the function-space regularizers used in continual learning, which keep the new model's outputs close to the old one's~\citep{li2017learning}; it trades some speed of improvement for stability across rounds.
\end{minipage}

\section{Conclusion}\label{sec:conclusion}
A robot need not reason at every step to benefit from a general-purpose agent. What it needs is for the agent's reasoning to happen once, in the right place, and to leave a lasting change in the policy. Agentic Test-Time Policy Optimization realizes this through a cycle of experience, imagination, and learning: the policy reveals where it fails, the agent imagines and tests local corrections in an agentic harness, and learning turns the successful ones into behavior the policy executes on its own. Our results point to three lessons. First, knowledge and control can be decoupled: the agent contributes what to change, the policy contributes how to act, and one corrected chunk is often enough to turn a failure into a success. Second, compute becomes a resource for robot learning: deeper search yields better experience without more demonstrations and without any cost at deployment. Third, the paradigm does not depend on a particular policy or agent, so better foundation policies provide better priors and stronger agents provide better search. The same procedure carries over to a real robot, where the updated policy succeeds on 20 of 30 matched trials, against 4 for continued SFT. Slow, deliberate reasoning is thereby amortized into fast, real-time behavior, and progress in general-purpose models becomes a direct source of progress in robot policies.

\paragraph{Limitations and future work.}
The policy does not yet absorb everything the agent discovers. Across rounds, agentic-search success keeps rising while standalone success saturates, and without KL regularization the policy forgets what it had learned. More rounds of search therefore do not yet translate into a steadily better policy. We see this as a problem of continual learning for foundation policies: how a policy can keep internalizing agent-generated experience across rounds, tasks, and environments while retaining its existing competence. A second direction is the agentic paradigm itself. Here the agent corrects failures on given tasks inside a simulator it constructs; future agents could choose what the policy should learn next, build richer worlds to imagine in, and close the loop with real-world experience, moving from correcting a policy toward teaching it continually.

\bibliography{references}
\bibliographystyle{colm2025_conference}
\clearpage
\appendix
\section{Notation}\label{app:notation}
\begin{table}[htbp]
\centering
\caption{Notation for agent-guided rollout search and Flow-GRPO policy optimization.}
\label{tab:notation}
\small
\begin{tabular}{@{}p{0.25\linewidth}@{\hspace{0.025\linewidth}}p{0.725\linewidth}@{}}
\toprule
\textbf{Symbol} & \textbf{Definition} \\
\midrule
\multicolumn{2}{@{}l}{\textit{Policy and task objective}} \\
$k, K$ & Policy improvement round and total number of rounds. \\
$\theta, \theta_k$ & Trainable policy parameters and their frozen values at the start of round $k$. \\
$\pi_0, \pi_k, \pi_{\theta_K}$ & Pretrained policy $\pi_{\theta_0}$, round-$k$ policy $\pi_{\theta_k}$, and final policy. \\
$\mathcal S, \tau$ & Simulator and a rollout executed in it. \\
$p_{\pi_\theta}, p_k$ & Rollout distributions induced by $\pi_\theta$ and $\pi_k$, respectively. \\
$R(\tau), J(\theta)$ & Task return of rollout $\tau$ and its expectation under $p_{\pi_\theta}$. \\
$\phi, r_\phi(\tau)$ & Agent and its rubric score for $\tau$, used in both search and policy learning. \\
\midrule
\multicolumn{2}{@{}l}{\textit{Agent-guided rollout search}} \\
$q, q_k^\star$ & Candidate rollout distribution and the optimum under the divergence penalty $D_{\mathrm{KL}}(q\,\|\,p_k)/\beta$. \\
$\beta, Z_k$ & Rubric reweighting strength and normalizing constant for $q_k^\star$. \\
$j, J$ & Search iteration and number of search iterations per round. \\
$q_{k,j}, \bar q_{k,j}$ & Rollout distribution at iteration $j$ and the distribution after proposing edits but before rubric selection. Initially $q_{k,0}=p_k$. \\
$\mathcal H_{k,j}$ & Search history available before iteration $j$ of round $k$. \\
$K_\phi(\tau'\mid\tau,\mathcal H_{k,j})$ & Proposal kernel for candidate $\tau'$ after the agent edits $\tau$ and $\pi_k$ generates the continuation. \\
$\eta_j, Z_{k,j}$ & Rubric selection strength and normalizing constant for the update to $q_{k,j+1}$. \\
$\mathcal D_k$ & Successful search rollouts retained in round $k$. \\
\midrule
\multicolumn{2}{@{}l}{\textit{Rubric-guided policy optimization}} \\
$G, i, \tau_i$ & Group size, rollout index, and $i$-th rollout. Each group shares a task and initial simulator state. \\
$\bar r_\phi, \sigma_r$ & Mean and standard deviation of the rubric scores within a group. \\
$\hat A_i, \varepsilon_{\mathrm{num}}$ & Group-relative advantage of $\tau_i$ and the numerical stabilizer added to its denominator. \\
$t, s_{i,t}, a_{i,t}$ & Environment step, conditioning state, and action chunk for rollout $i$ at step $t$. \\
$m, M, x_{i,t}^m$ & Denoising step, total number of denoising steps, and intermediate action chunk, with $x_{i,t}^0=a_{i,t}$. \\
$u_m, h_m, \sigma_m$ & Flow time, step size, and diffusion coefficient at denoising step $m$. \\
$P_\theta^m, \rho_{i,t,m}(\theta)$ & Gaussian transition distribution and the ratio of its density under $\theta$ to that under $\theta_k$ for the sampled transition. \\
$v_\theta, \Delta v_{i,t,m}(\theta)$ & Velocity field and its difference from the frozen field $v_{\theta_k}$ at the same input. \\
$\delta, \lambda, c_m$ & Ratio clipping half-width, KL penalty weight, and step-specific coefficient relating squared velocity difference to transition KL. \\
$\mathcal L(\theta)$ & Clipped, KL-regularized Flow-GRPO loss minimized during the policy update. \\
\bottomrule
\end{tabular}
\end{table}

\clearpage

\section{Analysis of Test-Time Policy Optimization}
\label{app:analysis}

We assume a bounded rubric $r_\phi$, fixed within each
round, and well-defined KL divergences.

\paragraph{Rubric-weighted improvement.}
For $q\ll p_k$, let
$\mathcal F_\beta(q)=
\mathbb E_q[r_\phi]-\beta^{-1}D_{\mathrm{KL}}(q\|p_k)$.
Substituting
$q_k^\star=p_k\exp(\beta r_\phi)/Z_k$ gives
\begin{equation} \label{eq:derivation}
    \mathcal F_\beta(q)
    =
    \frac{\log Z_k}{\beta}
    -
    \frac{1}{\beta}
    D_{\mathrm{KL}}(q\|q_k^\star).
\end{equation}
Nonnegativity of KL establishes
Eq.~\eqref{eq:reward_tilted_prior} as the maximizer.
This improvement reweights behaviors within the
prior's support; agent proposals additionally
modify the behaviors being evaluated.

\paragraph{Selection gain and search depth.}
Conditioning on the search history, write
$q=q_{k,j}$, $\bar q=\bar q_{k,j}$, and
$q^+=q_{k,j+1}$.
Since $q^+\propto\bar q\exp(\eta_j r_\phi)$,
expanding both KL terms yields
\begin{equation}
\begin{aligned}
    \eta_j\big(
    \mathbb E_{q^+}[r_\phi]-\mathbb E_{\bar q}[r_\phi]
    \big)
    &=
    D_{\mathrm{KL}}(q^+\|\bar q) +D_{\mathrm{KL}}(\bar q\|q^+)
    \geq0.
\end{aligned}
\label{eq:selection_gain}
\end{equation}
Selection therefore improves expected rubric score
relative to $\bar q$, but improvement over $q$ also
depends on the proposal step.
Without proposal modifications,
\begin{equation}
    q_{k,J}(\tau)
    \propto
    p_k(\tau)\exp\left(
        r_\phi(\tau)\sum_{j=0}^{J-1}\eta_j
    \right).
\end{equation}
At fixed $\sum_j\eta_j=\beta$, this distribution
is independent of $J$. Thus, depth-dependent changes
in the idealized search arise from agent proposals
and their use of accumulated feedback, rather than
repeated reweighting alone.

\paragraph{Velocity penalty and transition KL.}
For the Flow-GRPO SDE~\citep{liu2026flow}, the current
and reference transitions share covariance
$\sigma_m^2h_m I$. At the same conditioning state,
their mean difference is
\begin{equation}
    \Delta\mu_m
    =
    -h_m\left(
        1+\frac{\sigma_m^2(1-u_m)}{2u_m}
    \right)\Delta v_m,
\end{equation}
where $\Delta v_m=v_\theta-v_{\theta_k}$ and
$h_m,u_m,\sigma_m>0$.
The Gaussian KL formula then gives
\begin{equation}
\begin{aligned}
    D_{\mathrm{KL}}(P_\theta^m\|P_{\theta_k}^m)
    &=
    \frac{\|\Delta\mu_m\|_2^2}{2\sigma_m^2h_m}   =   \frac{h_m}{2}
    \left(
        \frac{1}{\sigma_m}
        +\frac{\sigma_m(1-u_m)}{2u_m}
    \right)^2
    \|\Delta v_m\|_2^2,
\end{aligned}
\end{equation}
establishing Eq.~\eqref{eq:velocity_kl} for
denoising transitions, not the final action marginal.

\section{Additional Results}\label{app:results}

\subsection{Qualitative Examples of Agent-Guided Search}
\label{app:qualitative}

\begin{figure}[ht]
    \centering
    \includegraphics[width=0.95\linewidth]{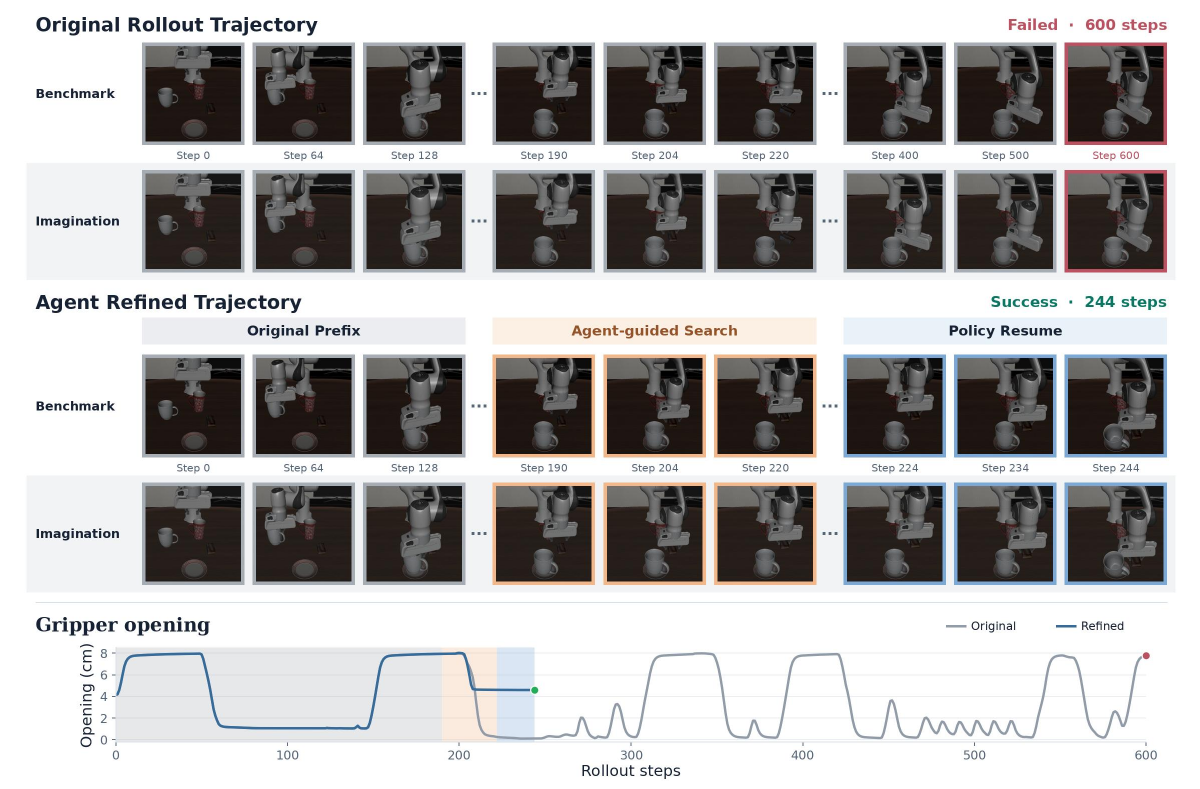}
    \caption{\textbf{LIBERO-Plus, example 1.} Task: \textit{``put the white mug on the plate and put the chocolate pudding to the right of the plate''}. The original rollout places the mug but never moves the pudding; the edit grasps and lifts the pudding. The bottom plot shows the gap between the two gripper fingers: after the edit, the refined gripper stays open around the pudding, while the original gripper closes on nothing.}
    \label{fig:case-libero-1}
\end{figure}

\begin{figure}[ht]
    \centering
    \includegraphics[width=0.95\linewidth]{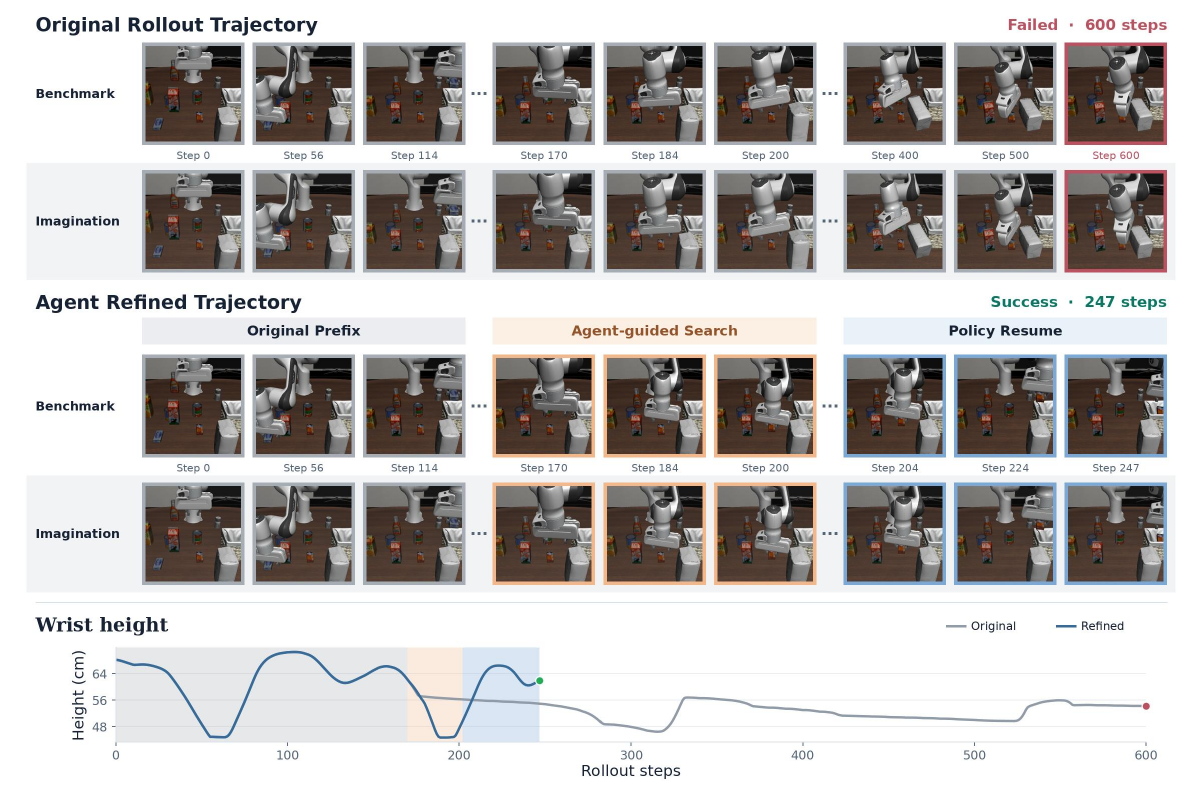}
    \caption{\textbf{LIBERO-Plus, example 2.} Task: \textit{``put both the cream cheese box and the butter in the basket''}. The original rollout leaves the butter outside the basket; the edit lowers the wrist to grasp it. The bottom plot shows the vertical position of the wrist: the refined wrist drops below the original during the edit and rises again as the policy lifts the butter.}
    \label{fig:case-libero-2}
\end{figure}

\begin{figure}[ht]
    \centering
    \includegraphics[width=0.95\linewidth]{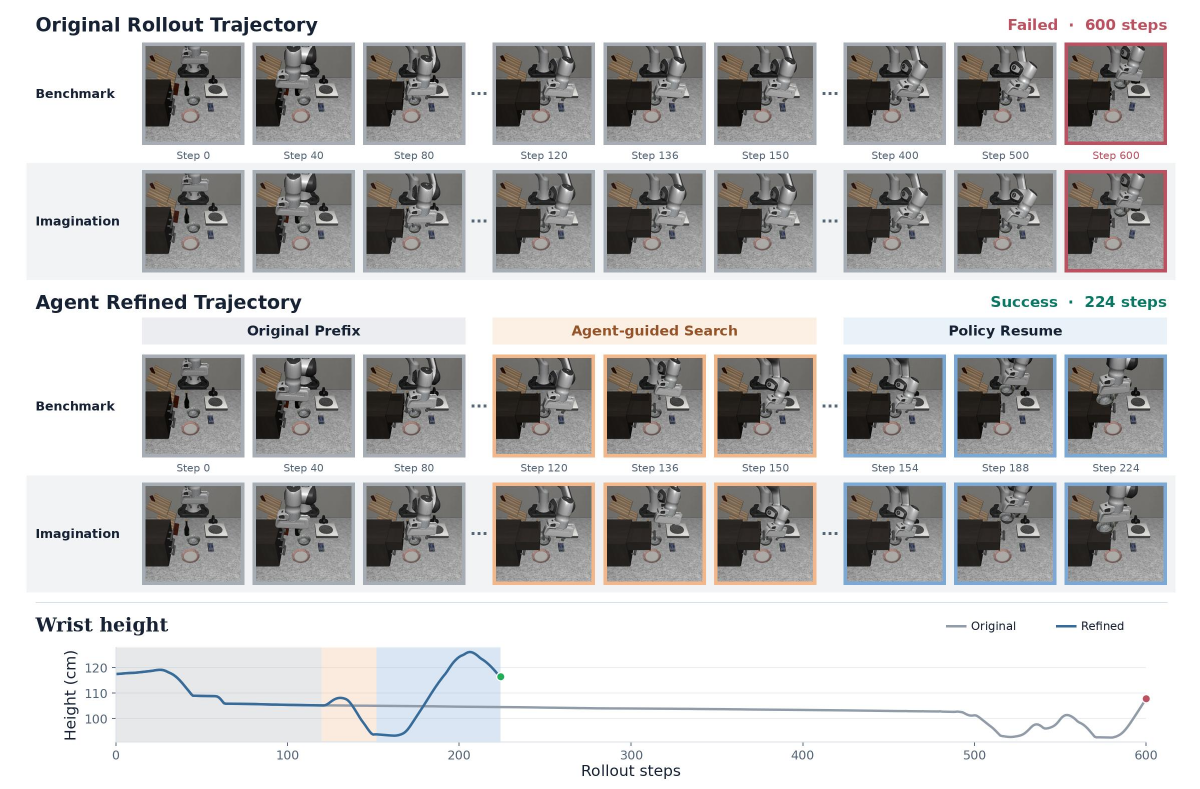}
    \caption{\textbf{LIBERO-Plus, example 3.} Task: \textit{``Open the top layer of the drawer and put the bowl inside''}. The original rollout keeps reaching near the drawer and leaves the bowl outside; the edit lowers and reorients the wrist toward the bowl. The bottom plot shows the vertical position of the wrist: the refined wrist drops during the edit and then rises as the policy lifts the bowl into the drawer.}
    \label{fig:case-libero-3}
\end{figure}

\begin{figure}[ht]
    \centering
    \includegraphics[width=0.95\linewidth]{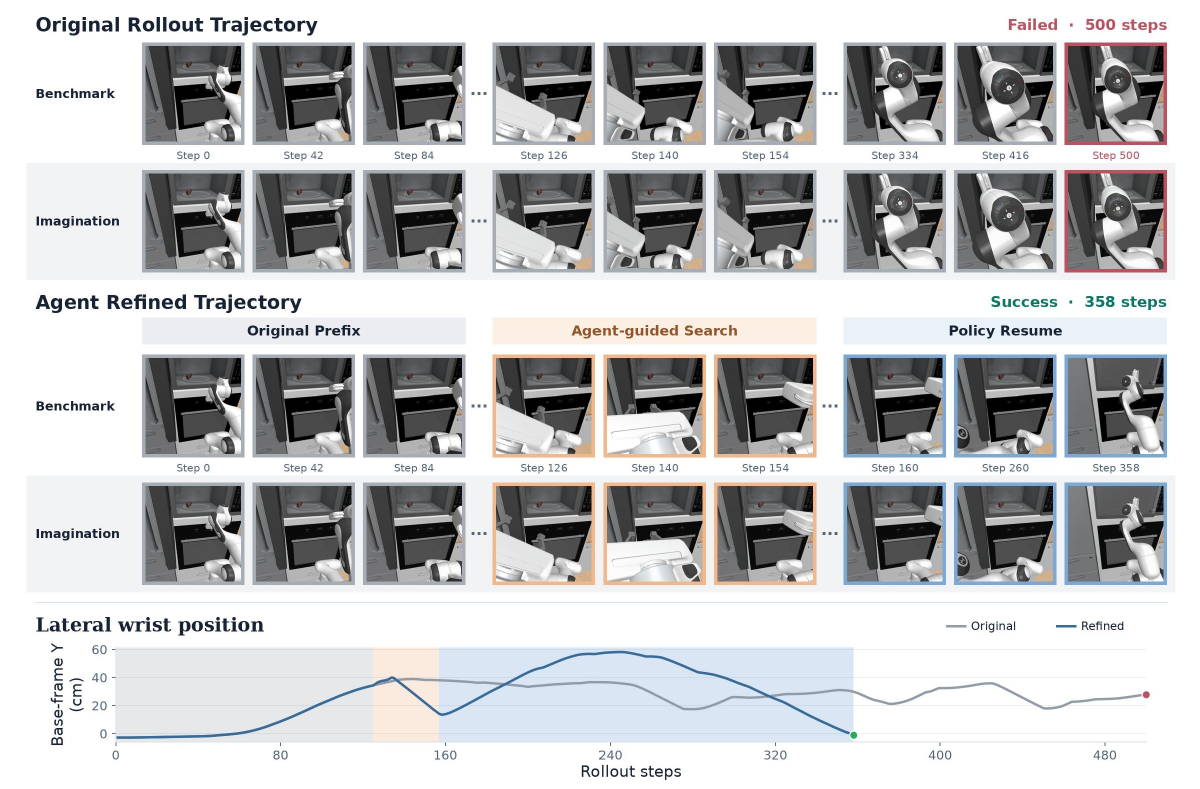}
    \caption{\textbf{RoboCasa, example 1.} Task: \textit{``close the microwave door''}. The original rollout reaches around the opening and leaves the door open; the edit repositions the wrist sideways for the closing motion. The bottom plot shows the side-to-side position of the wrist in the robot base frame: the edit moves the refined wrist toward the base centerline, away from the original path.}
    \label{fig:case-robocasa-1}
\end{figure}

\begin{figure}[ht]
    \centering
    \includegraphics[width=0.95\linewidth]{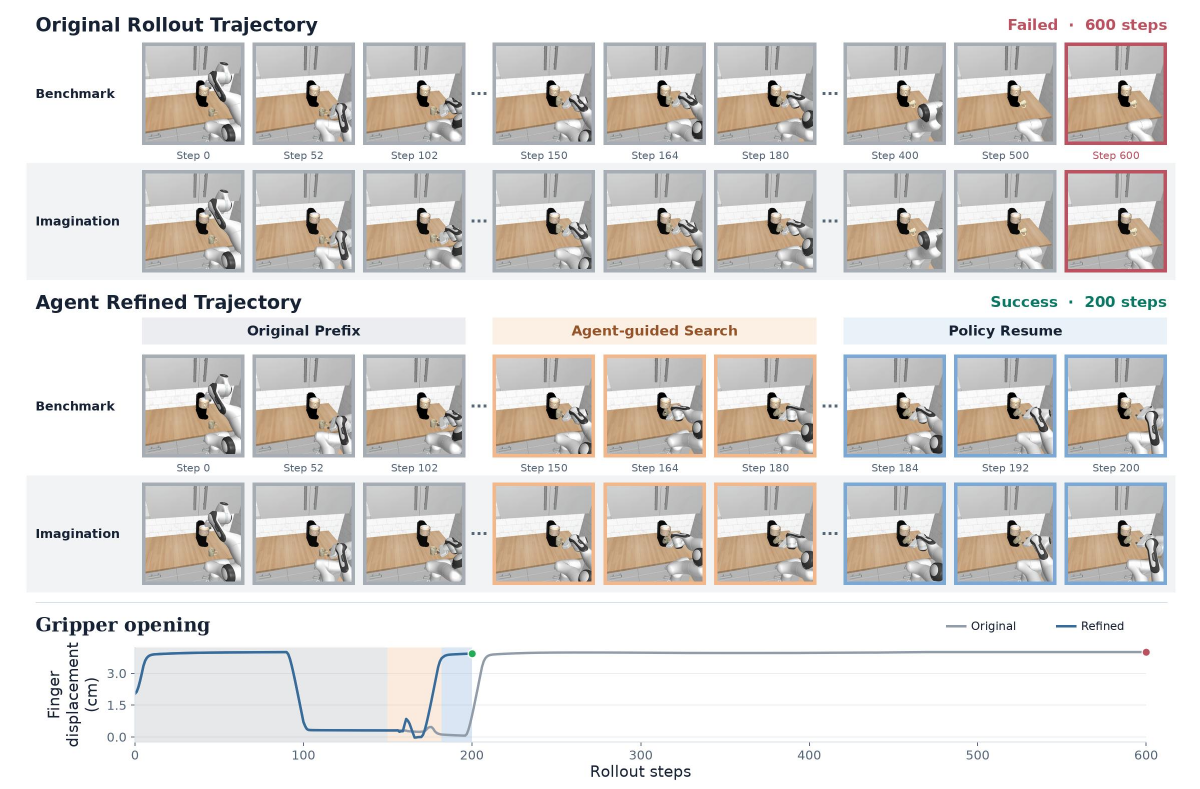}
    \caption{\textbf{RoboCasa, example 2.} Task: \textit{``pick the mug from the counter and place it under the coffee machine dispenser''}. The original rollout leaves the mug beside the dispenser; the edit adjusts the placement and opens the fingers near the dispenser. The bottom plot shows the displacement of one gripper finger joint as a proxy for gripper opening: the refined gripper opens to release the mug, while the original stays closed.}
    \label{fig:case-robocasa-2}
\end{figure}

\begin{figure}[ht]
    \centering
    \includegraphics[width=0.95\linewidth]{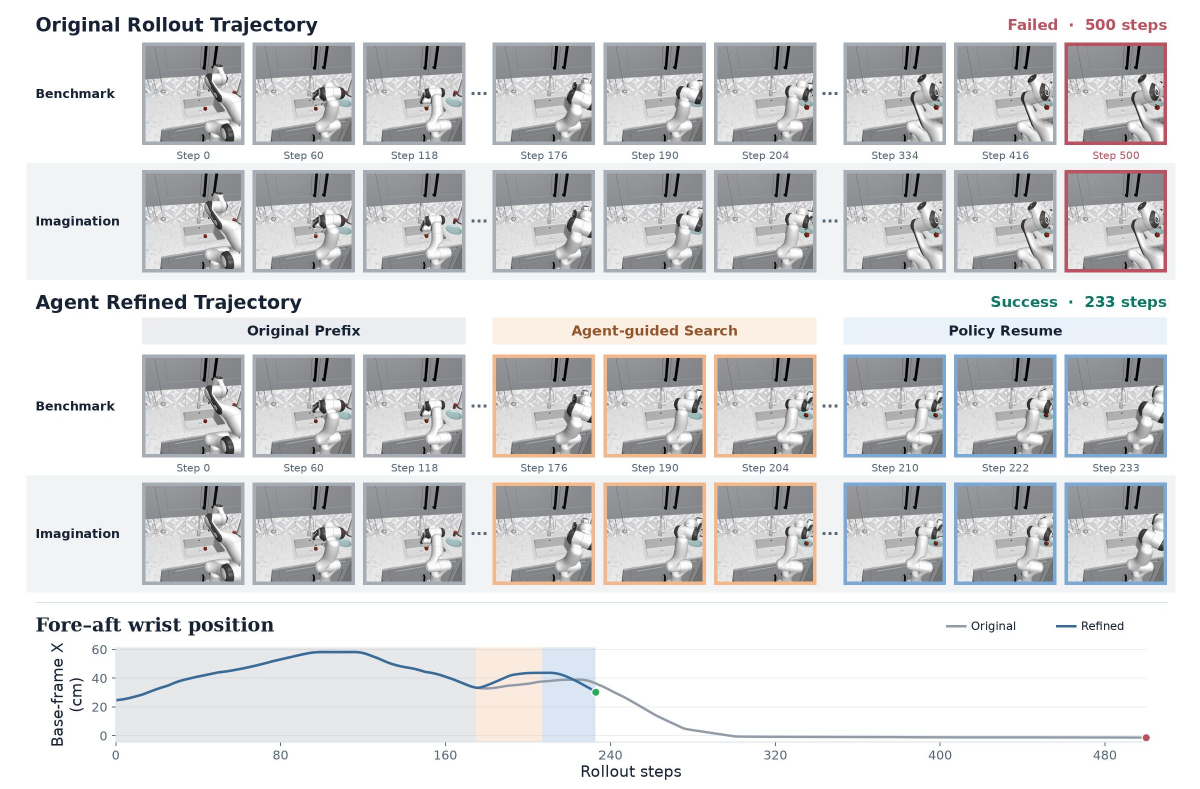}
    \caption{\textbf{RoboCasa, example 3.} Task: \textit{``pick the bell pepper from the sink and place it on the plate located on the counter''}. The original rollout leaves the pepper beside the plate; the edit extends the wrist farther forward while carrying it. The bottom plot shows the front-to-back position of the wrist in the robot base frame, where larger values are farther forward: the refined wrist reaches farther than the original.}
    \label{fig:case-robocasa-3}
\end{figure}

\begin{figure}[ht]
    \centering
    \includegraphics[width=0.95\linewidth]{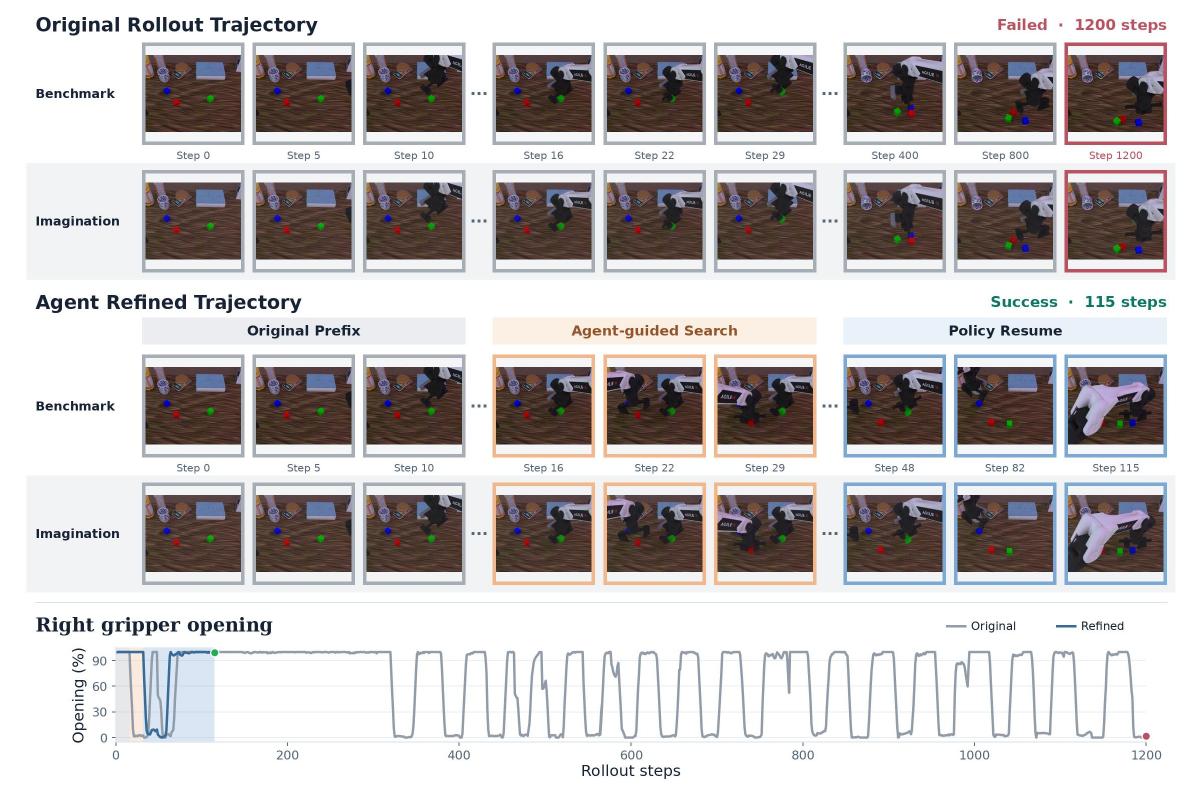}
    \caption{\textbf{RoboTwin 2.0, example 1.} Task: \textit{``Start by placing red block to the left, followed by green block next to red block, and end with blue block on the far right.''} The original rollout picks up the green block first and never reaches the requested order; the edit keeps the right gripper open while the left arm approaches the red block. The bottom plot shows the opening of the right gripper: it stays fully open in the refined rollout, while it closes early in the original.}
    \label{fig:case-robotwin-1}
\end{figure}

\begin{figure}[ht]
    \centering
    \includegraphics[width=0.95\linewidth]{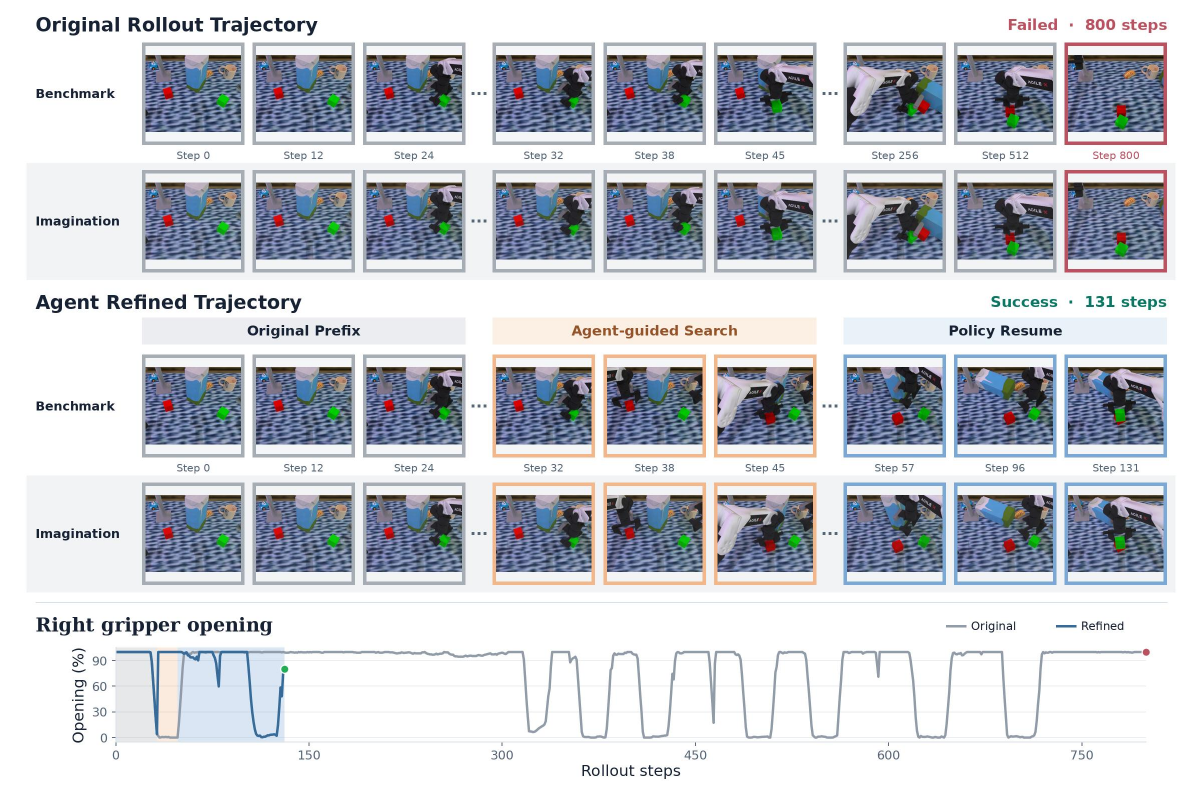}
    \caption{\textbf{RoboTwin 2.0, example 2.} Task: \textit{``Move red block to the center, then put green block on top.''} The original rollout grabs the green block too early and leaves it beside the red block; the edit sets the green block down while the other arm approaches the red block. The bottom plot shows the opening of the right gripper: it opens during the edit in the refined rollout, while it stays nearly closed in the original.}
    \label{fig:case-robotwin-2}
\end{figure}

\begin{figure}[ht]
    \centering
    \includegraphics[width=0.95\linewidth]{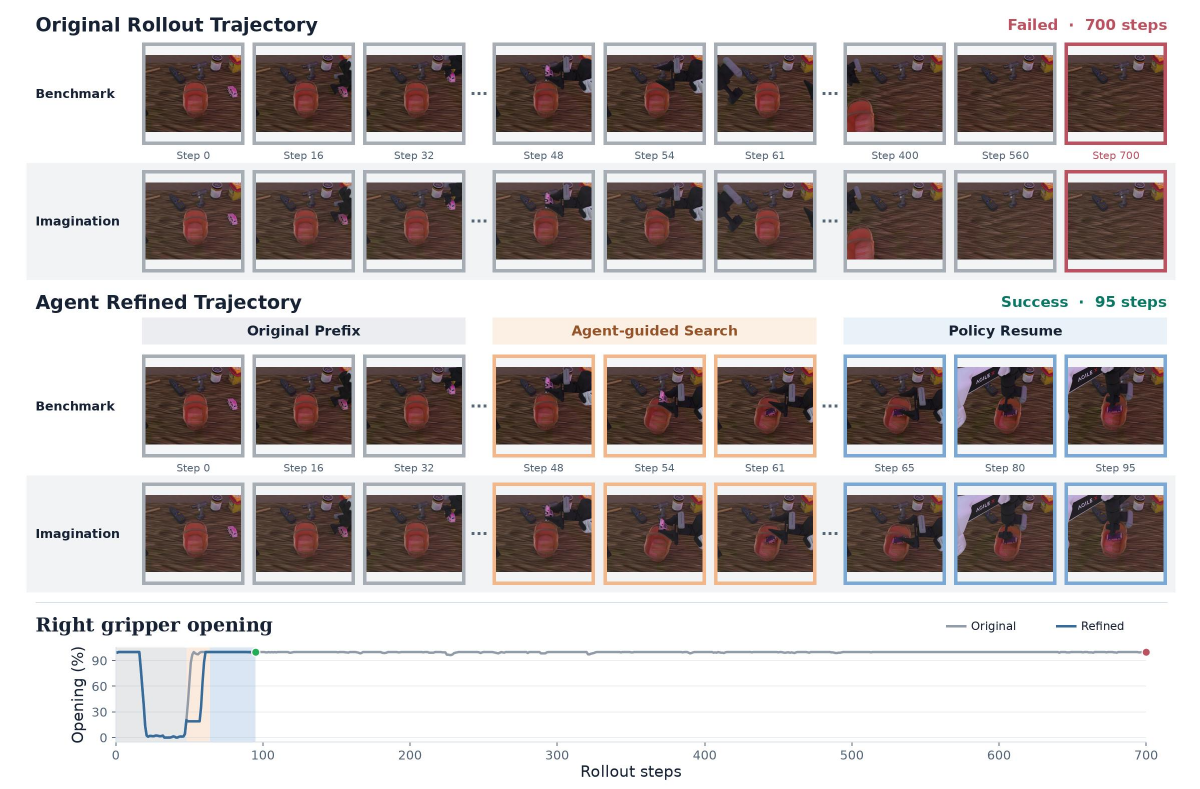}
    \caption{\textbf{RoboTwin 2.0, example 3.} Task: \textit{``Grab the compact toycar with shiny black tires, put it in the basket with rounded edges, move the basket with rounded edges.''} The original rollout moves the basket without the toy car inside; the edit keeps the right gripper closed longer and releases the car over the basket. The bottom plot shows the opening of the right gripper: the refined gripper opens later than the original, once the car is above the basket.}
    \label{fig:case-robotwin-3}
\end{figure}

\begin{figure}[ht]
    \centering
    \includegraphics[width=0.85\linewidth]{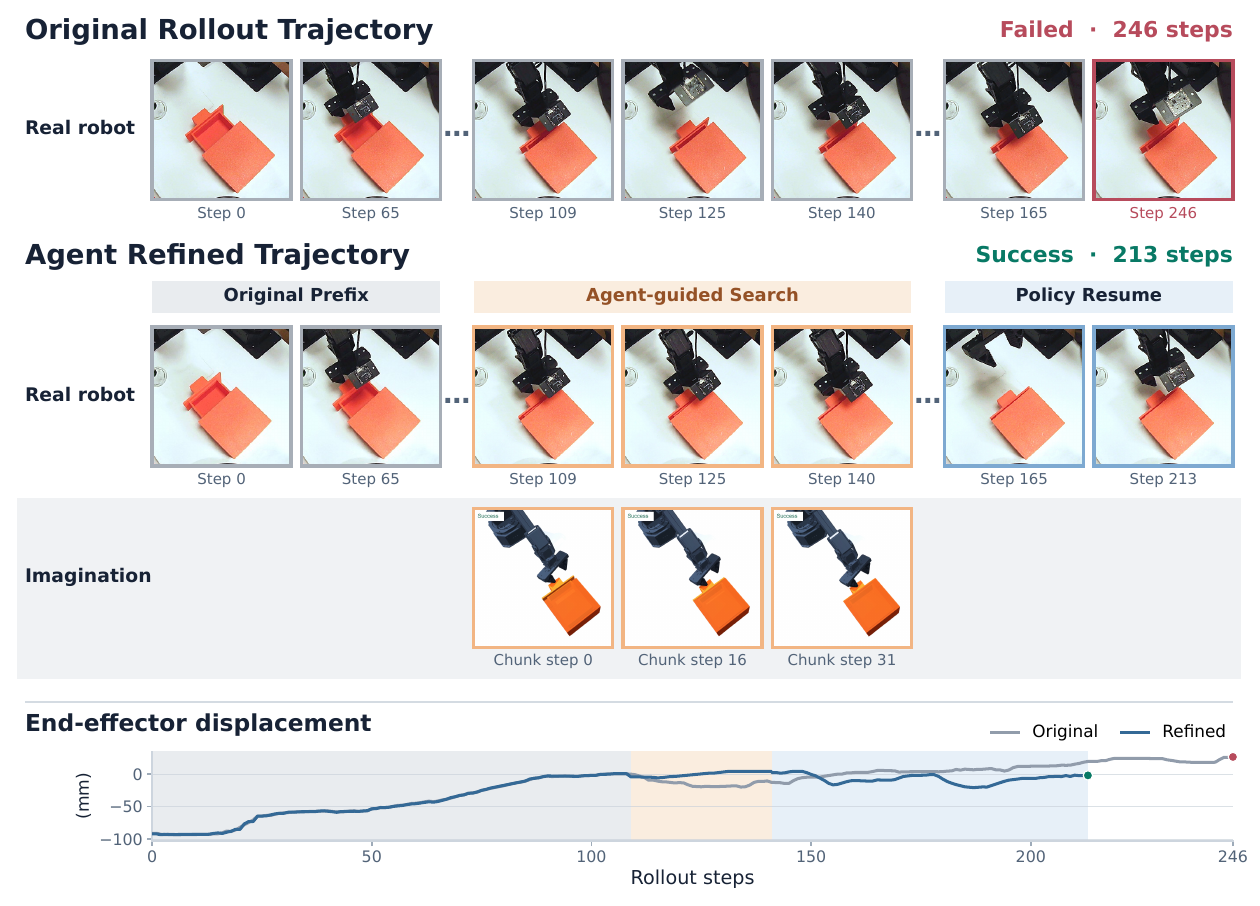}
    \caption{\textbf{Real robot.} Task: \emph{``Close the orange drawer.''} The original rollout leaves the drawer partially open; the edit advances the gripper inward along the drawer rails and briefly holds position. The \emph{Imagination} row shows the edited chunk in the simulator constructed by the agent. The bottom plot shows the end-effector displacement: the refined rollout departs from the original during the edit and ends once the drawer is closed.}
    \label{fig:case-real-1}
\end{figure}

Figures~\ref{fig:case-libero-1}--\ref{fig:case-robotwin-3} show three examples from each simulation benchmark, and Fig.~\ref{fig:case-real-1} shows one on the real robot. In each figure, the top block is the original rollout, which fails, and the bottom block is the refined rollout: the original prefix (gray), the chunk edited by the agent (orange), and the policy resuming control (blue). The \emph{Benchmark} and \emph{Real robot} rows show the actual execution, and the \emph{Imagination} row shows the simulator constructed by the agent; on the real robot it covers only the edited chunk. The bottom plot tracks one task-relevant signal, with the original rollout in gray and the refined rollout in blue.

\clearpage

\clearpage

\section{Reproducibility Details}\label{app:reproducibility}

\subsection{Agentic Harness and Rubric}
\label{app:harness}

For each benchmark, the agent builds a standalone simulation interface that exposes environment reset, stepping, replay of a recorded action prefix, and rubric evaluation. The interface reuses the scene assets, controllers, and initial states of the underlying benchmark; everything the search interacts with is provided by the agent-built interface.

The rubric $r_\phi$ is binary and is produced inside the harness. The same rubric is used to accept candidates during search and to select experience for policy optimization. We validated it against the native success signal of each benchmark on 5{,}000 LIBERO-Plus, 1{,}000 RoboCasa, and 1{,}000 RoboTwin~2.0 rollouts, and the two agreed on every rollout. On the simulated benchmarks, all reported success rates are computed with the native success criterion of the benchmark. On the real robot, a human operator assigns a binary whole-task outcome using the criteria in Sec.~\ref{app:real}.

\subsection{Agent-Guided Search}
\label{app:search}

For each failed rollout, the agent receives the task instruction, frames sampled from the rollout, and a concise summary of the recorded states and actions. It diagnoses the earliest consequential error, selects an anchor step, and proposes one contiguous action edit. A candidate is executed by replaying the unmodified prefix of the original failed rollout up to the anchor, applying the edited chunk, and returning control to the current policy $\pi_k$, which continues in closed loop from the resulting observation under the original task and step budget. Every candidate starts from the original failed rollout. From the second candidate on, the agent also receives the outcome of the previous attempt, its rubric result, and the relevant harness details. Search stops at the first candidate accepted by the rubric or after $J$ candidates. All results in Table~\ref{tab:main} use $J=4$ with GPT-6.1 Sol as the agent. Table~\ref{tab:edit-interface} lists the edit interface for each setting.

\begin{table}[h]
\centering
\small
\caption{Edit interface per setting. \emph{Horizon} is the number of actions the policy predicts and the number it executes before re-planning. \emph{Edit start} gives the environment steps at which the agent may begin its edit (the legal anchors). \emph{Edit output} is the form in which the agent specifies the edited actions. All edits span 32 environment steps.}
\label{tab:edit-interface}
\begin{tabular}{llll}
\toprule
Setting & Horizon & Edit start & Edit output \\
\midrule
Fast-WAM, LIBERO-Plus   & 32 / 10 & every 10 steps & local control program \\
$\pi_{0.5}$, LIBERO-Plus & 10 / 5  & every 5 steps  & local control program \\
$\pi_{0.5}$, RoboCasa    & 50 / 25 & any step       & explicit arm and gripper actions \\
$\pi_{0.5}$, RoboTwin~2.0 (R) & 50 / 25 & any step & explicit arm and gripper actions \\
\bottomrule
\end{tabular}
\end{table}

\subsection{Policy Optimization}
\label{app:optim}

Table~\ref{tab:hparams} lists the optimization settings. In each round, the policy is updated on the rollouts accepted by the rubric, which are the successful rollouts of $\pi_k$ and the accepted refined rollouts; failed rollouts receive zero weight. Training uses the flow-matching loss of each policy: the action and video terms with equal weight for Fast-WAM, and the action term for $\pi_{0.5}$. Steps inside the agent's edit are weighted by 5 and all other steps by 1. $\lambda$ is the coefficient of the regularization term toward the frozen round-$k$ policy $\theta_k$.

\begin{table}[h]
\centering
\small
\caption{Policy optimization settings. All runs use AdamW with a constant learning rate of $10^{-6}$ and gradient-norm clipping at 1. \emph{Rollouts} and \emph{Epochs} are per round. \emph{Window} is the length and stride of the training windows in environment steps. Also, we set a group size as $G=4$ across all tasks.}
\label{tab:hparams}
\begin{tabular}{lcccccc}
\toprule
Setting & Rounds $K$ & Rollouts & Epochs & Window & Batch size & $\lambda$ \\
\midrule
Fast-WAM, LIBERO-Plus    & 5 & full suite & 2  & 32 / 10 & 72 & 0.1 \\
$\pi_{0.5}$, LIBERO-Plus & 5 & full suite & 2  & 10 / 10 & 72 & 0.1 \\
$\pi_{0.5}$, RoboCasa    & 5 & 200 & 20 & 50 / 25 & 16 & 0.01 \\
$\pi_{0.5}$, RoboTwin~2.0 (R) & 5 & 400 & 20 & 50 / 25 & 16 & 0.01 \\
\bottomrule
\end{tabular}
\end{table}

On LIBERO-Plus, \emph{full suite} means one rollout of $\pi_k$ on every variant of the suite (Sec.~\ref{app:eval}). On RoboCasa, optimization starts from the public \texttt{pi05-robocasa-H50} checkpoint. All parameters of each policy are fine-tuned; the parameter counts of $\pi_{0.5}$ differ across benchmarks because the checkpoints use different network configurations. All runs use 8 NVIDIA A800 GPUs with 80\,GB of memory each. Table~\ref{tab:compute} reports the number of trainable parameters and the time per round.

\begin{table}[h]
\centering
\small
\caption{Trainable parameters and wall-clock time per round on 8 A800 GPUs. \emph{Training} is the policy update alone; \emph{Full round} also includes rollout collection and agent-guided search. On LIBERO-Plus the training time depends on the suite, from the shortest (Spatial) to the longest (Long).}
\label{tab:compute}
\begin{tabular}{lccc}
\toprule
Setting & Trainable parameters & Training (h) & Full round (h) \\
\midrule
Fast-WAM, LIBERO-Plus    & 6.02B & 2.2--4.6 & -- \\
$\pi_{0.5}$, LIBERO-Plus & 3.62B & 2.3--5.4 & -- \\
$\pi_{0.5}$, RoboCasa    & 4.14B & 2.6--2.8 & 4.8--5.2 \\
$\pi_{0.5}$, RoboTwin~2.0 (R) & 3.35B & 4.2--4.7 & 8.6--9.1 \\
\bottomrule
\end{tabular}
\end{table}

\subsection{Evaluation and Baselines}
\label{app:eval}

On LIBERO-Plus we evaluate on the full benchmark, with one episode per variant: 2{,}402 Spatial, 2{,}518 Object, 2{,}591 Goal, and 2{,}519 Long. On RoboCasa we use a fixed panel of 200 episodes covering the 24 tasks. On RoboTwin~2.0 we use the Randomized setting with a fixed panel of 400 episodes covering the 50 tasks. Following the test-time setting, optimization and evaluation use the same set of initial conditions; the evaluation rollouts themselves are never used for training.

Results for OpenVLA-OFT, OpenVLA-OFT+, OpenVLA-One, and SRPO in Table~\ref{tab:main} are taken from the original papers. The Fast-WAM + SFT baseline is trained only on expert demonstrations: 15{,}874 episodes from the LeRobot release of the LIBERO-Plus four-suite dataset\footnote{\url{https://huggingface.co/datasets/Sylvest/libero_plus_data_4suite}, revision \texttt{1a0f5c9}.} (4{,}320 Spatial, 4{,}520 Object, 4{,}243 Goal, and 2{,}791 Long). It uses the same training loss and optimization settings as our method, so the two differ only in the training data.

\subsection{Analysis Experiments}
\label{app:analysis-exp}

\paragraph{Test-time compute scaling (Fig.~\ref{fig:scaling}).}
We use the Fast-WAM base policy on a fixed LIBERO-Plus panel of 200 conditions, with 50 per suite and 5 per task. The base policy succeeds on 135 of them, and the remaining 65 enter the search. The vertical axis is $(135 + n_J)/200$, where $n_J$ is the number of failed conditions solved within search depth $J\in\{1,2,4,8,16\}$. A condition counts as solved only if the refined rollout succeeds and a paired control that replays the original actions from the same anchor still fails. All eight agents use medium reasoning effort. The horizontal axis is the cumulative API cost computed from the token usage of each agent, including cached tokens.

\paragraph{Single-chunk edit versus agent takeover (Table~\ref{tab:local-vs-full}).}
We use fixed panels of 200 episodes on LIBERO-Plus, 200 on RoboCasa, and 100 on RoboTwin~2.0; base success rates are measured on these panels and therefore differ slightly from Table~\ref{tab:main}. Both strategies replay the prefix of the same failed rollout. With a single-chunk edit, the agent changes one chunk and the policy resumes. With takeover, the agent controls the robot from the anchor to the end of the episode.

\paragraph{Training on takeover trajectories (Table~\ref{tab:data-ablation}).}
We train a small Fast-WAM model with about 2.5M parameters from random initialization on a single LIBERO drawer task. Each run takes 50{,}000 steps with AdamW, batch size 16, and a learning rate decayed from $3\times10^{-4}$ to $3\times10^{-5}$ on a cosine schedule. We train three seeds per data recipe and evaluate each on the same 50 perturbed LIBERO-Plus conditions. The takeover trajectories are successful episodes in which the agent controlled the remaining suffix. In the first group, the three recipes are the 33 LIBERO demonstrations of the task, the same set plus 200 LIBERO-Plus demonstrations, and that set plus 49 takeover trajectories. In the second group, the base is 50 LIBERO-Plus demonstrations, and the replacement recipe substitutes 25 of them with 25 of the 49 takeover trajectories.

\paragraph{KL regularization (Fig.~\ref{fig:kl}).}
The two curves use $\lambda=0.01$ and $\lambda=0$, with all other RoboCasa settings in Table~\ref{tab:hparams} unchanged.

\subsection{Prompt Template}
\label{app:prompt}

The search prompt follows the condensed template below. Fields in braces are filled per setting, with the edit length, legal anchors, and action schema of Table~\ref{tab:edit-interface}.

\begin{tcolorbox}[colback=black!4, colframe=black!35, boxrule=0.4pt, arc=2pt,
  left=6pt, right=6pt, top=2pt, bottom=2pt, fontupper=\small]
\begin{verbatim}
Task: {instruction}
Evidence: {sampled frames and concise state/action evidence}
Setting: {edit length, legal anchors, action schema, original step budget}
Earlier outcomes: {result, rubric outcome, and harness details of
                   the previous attempt; omitted for the first candidate}

Diagnose the earliest consequential error in this failed rollout.
Choose one legal anchor and propose one contiguous action edit using
the supplied schema. Preserve the original prefix. After the edit,
the current policy resumes from the resulting observation under the
original task and step budget. Start from the original failed rollout
for every candidate. Return only the structured proposal.
\end{verbatim}
\end{tcolorbox}

\subsection{Real-World Setup}
\label{app:real}

\begin{figure}[ht]
    \centering
    \includegraphics[width=0.70\linewidth]{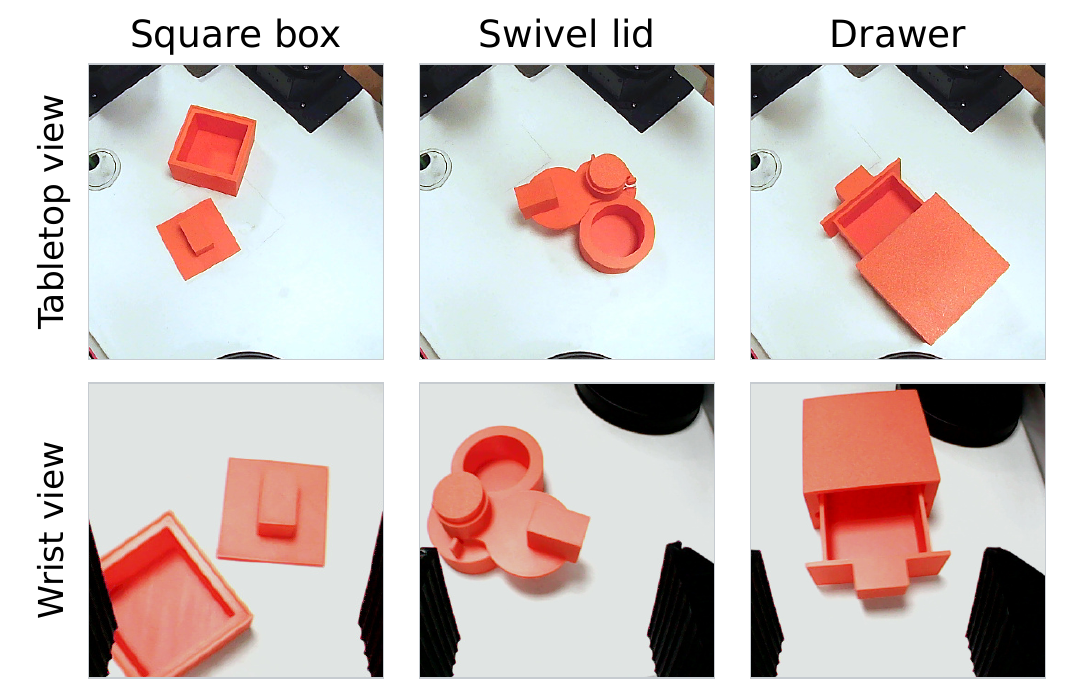}
    \caption{\textbf{Real-robot objects and camera views.} The square box, the swivel lid, and the drawer, as seen from the fixed tabletop camera (top) and the wrist camera (bottom). Each column shows the initial observation of one rollout. These two views are the visual input of the policy.}
    \label{fig:real-views}
\end{figure}

\paragraph{Platform and policy.}
We use a NexArm leader--follower pair. The follower has five arm joints and a gripper, and is observed by a fixed tabletop camera and a wrist camera at $640\times480$ resolution (Fig.~\ref{fig:real-views}). The policy receives both RGB views, the six measured joint positions, and the language instruction, and outputs six absolute position targets at a nominal rate of 25\,Hz. The policy is $\pi_{0.5}$; it predicts 25 actions per query, and the controller executes them asynchronously with a 5-action prefix.

\paragraph{Tasks.}
The tasks use three objects, shown in Fig.~\ref{fig:real-views}: a square box with a removable lid, a swivel lid that covers a circular opening, and a drawer. Each object gives two tasks, one for each direction of motion, for six tasks in total (Table~\ref{tab:real}). After each trial, the operator assigns a binary whole-task outcome according to the listed criterion.

\paragraph{Initial policy and failures.}
The demonstration set $\mathcal{D}_0$ contains 789 teleoperated demonstrations with varied object positions and orientations. Training $\pi_{0.5}$ on $\mathcal{D}_0$ for 150{,}000 steps gives the initial policy, which succeeds in 30 of 90 trials on the six tasks under varied placements. We collect 70 failed rollouts of this policy on the robot for refinement.

\paragraph{Agent-guided search.}
For each failure, the agent receives the task instruction, the tabletop and wrist frames, the measured joint positions, the original action sequence, and the operator's description of the failure. Through the harness it builds a local MuJoCo contact scene containing the tabletop, the gripper fingers, and the manipulated object, with object geometry modeled by compound boxes and cylinders and poses registered from the calibrated robot geometry and the camera views. The agent selects an intervention step and writes a replacement program, which is compiled into 32 six-channel position targets (1.28\,s). Forward kinematics maps the targets to finger poses in the simulated scene, and each candidate is evaluated under object masses of 0.06, 0.12, and 0.24\,kg and friction coefficients of 0.3, 0.6, and 1.0. The simulation covers the edited segment only, so the rubric scores this segment rather than the full rollout (Fig.~\ref{fig:rubric-real-robot}). We use GPT-6.2 Astra as the agent with $J=4$.

\paragraph{Physical execution and policy update.}
The selected edit is executed on the robot. The operator restores the initial scene from the recorded camera views, the controller replays the saved command prefix, executes the edit, and returns control to the policy, which continues from the new observation. Fig.~\ref{fig:case-main} shows one such execution, and Fig.~\ref{fig:case-real-1} shows the same case together with the simulated view of the edit. Of the 70 cases, 55 edits are judged locally correct and 30 lead to whole-task success; these 30 rollouts form $\mathcal{D}_1$. All training data are recorded on the robot. Starting from the initial policy, we run one round ($K=1$) of 30{,}000 update steps on $\mathcal{D}_0$ and $\mathcal{D}_1$ using NVIDIA A800 GPUs.

\paragraph{Evaluation.}
We evaluate on the 30 initial arrangements of the retained corrections. For each trial the operator restores the object pose and arm posture from the recorded initial views, and the policy executes the task from the beginning without any agent intervention. The baseline is continued SFT from the same initial policy. Fig.~\ref{fig:real-main} reports the results: 16 cases change from failure to success, 4 succeed under both policies, 10 fail under both, and none changes from success to failure.

\begin{table}[h]
\centering
\small
\caption{Real-robot tasks and whole-task success criteria.}
\label{tab:real}
\begin{tabular}{lp{9cm}}
\toprule
Task & Success criterion \\
\midrule
Close box & Lid fully covers the box, sits flat, and stays stable after release \\
Open box & Lid is removed and rests stably on the table after release \\
Uncover opening & Opening is fully exposed and stays open after the gripper withdraws \\
Cover opening & Opening is fully covered and stays covered after the gripper withdraws \\
Open drawer & Drawer reaches the fully open position and stays on its rails \\
Close drawer & Drawer front is fully seated and does not rebound \\
\bottomrule
\end{tabular}
\end{table}
\end{document}